\documentclass[sigconf]{acmart}
\usepackage{graphicx}
\usepackage{array}
\usepackage{multirow}
\usepackage{booktabs}
\usepackage[table]{xcolor}
\usepackage{graphicx}
\usepackage{rotating}
\usepackage{subcaption}
\usepackage{wrapfig}
\usepackage{enumitem}
\usepackage{booktabs}
\usepackage{tabularx}
\usepackage{hyperref}
\usepackage{url}

\usepackage{longtable}
\usepackage{booktabs}
\usepackage{array}
\usepackage{xcolor}
\usepackage{array} 
\newcolumntype{L}[1]{>{\raggedright\arraybackslash}p{#1}}
\usepackage{booktabs}
\usepackage{array}
\usepackage[table]{xcolor}
\definecolor{grouprow}{gray}{0.92}
\newcolumntype{M}[1]{>{\raggedright\arraybackslash}m{#1}}
\newcolumntype{Z}[1]{>{\centering\arraybackslash}m{#1}}
\newlength{\explw}
\usepackage{graphicx}
\usepackage{xcolor}
\definecolor{cardcol}{HTML}{555555}   
\newlength{\cardw}

\newcommand{\taxcard}[4]{%
  \setlength{\cardw}{\dimexpr0.325\textwidth-1.2pt\relax}%
  \setlength{\fboxsep}{0pt}\setlength{\fboxrule}{0.6pt}%
  \fcolorbox{cardcol}{white}{%
    \begin{minipage}[t]{\cardw}
      \colorbox{cardcol}{\parbox{\cardw}{\centering\color{white}\sffamily\bfseries\scriptsize\strut #1\strut}}\par
      \vspace{2pt}%
      \hspace*{3pt}%
      \begin{minipage}[c][1.7cm][c]{0.36\cardw}
        \centering\includegraphics[width=\linewidth,height=1.6cm,keepaspectratio]{#2}
      \end{minipage}\hfill
      \begin{minipage}[c][1.7cm][c]{0.57\cardw}
        \raggedright\scriptsize\linespread{0.95}\selectfont
        #3\par\vspace{2pt}
        \textit{Example:} #4
      \end{minipage}%
      \hspace*{3pt}\par
      \vspace{2pt}
    \end{minipage}%
  }%
}
\definecolor{catgray}{HTML}{D9E1F2}
\newcolumntype{L}[1]{>{\raggedright\arraybackslash}p{#1}}

\newcommand{\revise}[1]{\textcolor{black}{#1}}
\usepackage[normalem]{ulem}
\usepackage{xcolor}
\newcommand{\redsout}[1]{\textcolor{red}{\sout{#1}}}

\definecolor{headergray}{RGB}{240,240,240}
\definecolor{companyrow}{RGB}{235,244,250}   
\definecolor{regrow}{RGB}{237,247,237}       
\definecolor{otherrow}{RGB}{250,242,232}     
 
\newcolumntype{L}[1]{>{\raggedright\arraybackslash}p{#1}}
\newcolumntype{C}[1]{>{\centering\arraybackslash}p{#1}}
 \usepackage{xcolor}
\usepackage{array}
\usepackage{booktabs}

\definecolor{cellgreen}{HTML}{EAF3DE}
\definecolor{cellamber}{HTML}{FAEEDA}
\definecolor{cellblue}{HTML}{E6F1FB}
\definecolor{cellred}{HTML}{FCEBEB}

\newcolumntype{P}[1]{>{\raggedright\arraybackslash}p{#1}}
\renewcommand{\arraystretch}{0.88}
\AtBeginDocument{%
  }

\copyrightyear{2027}
\acmYear{2027}
\setcopyright{cc}
\setcctype{by}
\acmConference[CHI '27]{Proceedings of the 2027 CHI Conference on Human Factors in Computing Systems}{May 10--14, 2027}{Pittsburgh, PA, USA}
\acmBooktitle{Proceedings of the 2027 CHI Conference on Human Factors in Computing Systems (CHI '27), May 10--14, 2027, Pittsburgh, PA, USA}
\acmDOI{10.1145/3856830.3876824}
\acmISBN{979-8-4007-3071-9/2027/05}

\begin{document}

\title{Human, AI, or Both? Visual Vocabulary and Mental Models of Content Origin}

\author{Lili Dudas}
\email{lzd5436@psu.edu}
\affiliation{%
  \institution{Pennsylvania State University}
  \city{University Park}
  \state{Pennsylvania}
  \country{United States}
}

\author{Abigale Stangl}
\affiliation{%
  \institution{School of Industrial Design, Georgia Institute of Technology}
  \city{Atlanta}
  \state{Georgia}
  \country{United States}
}
\email{abigale.stangl@design.gatech.edu}

\author{Tanusree Sharma}
\email{tanusree.sharma@psu.edu}
\affiliation{%
  \institution{Pennsylvania State University}
  \city{University Park}
  \state{Pennsylvania}
  \country{United States}
}
\correspondingauthor

\begin{abstract}
With the rising prominence of AI generated content present on online information ecosystems, labeling content origin and provenance have been increasing crucial. Yet existing disclosure mechanisms including, AI label, indicators, provenance systems largely begin with designer-defined communication model, leaving unclear whether their visual vocabulary aligns with users’ mental models.
We investigated visual vocabulary 
through four co-design workshops with 28 participants, who produced 420 icon sketches representing human-created, human–AI-generated, and AI-generated content.
Our work synthesized participants’ icon sketches and visual metaphors with their sense-making of content origin and reasoning behind its visual representation. We identified visual convergence and semantic contestation as complementary criteria for evaluating candidate visual presentation of content. Our results provide a starting point for the creation of visual indicators for origin that build on shared visual associations while identifying promising candidates for standardization.

\end{abstract}



\begin{teaserfigure}
 \includegraphics[width=\textwidth]{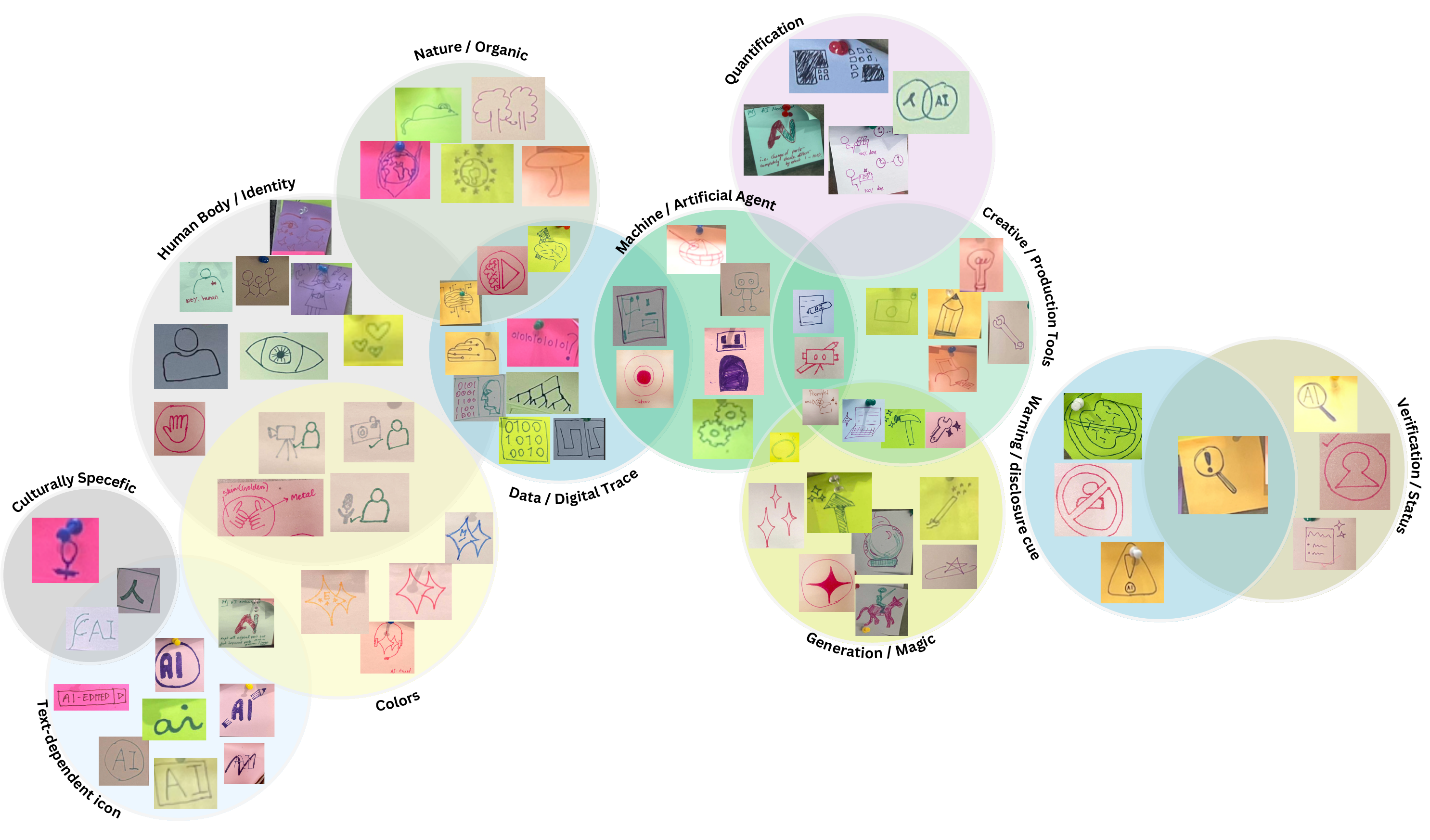}
  \caption{    Representative sketches from 420 participant-generated icons reveal overlapping visual vocabularies for human, AI, and hybrid content.
    Recurring metaphors show both convergence in visual representation and
    contestation in what familiar symbols mean. Shown are 80 representative
    sketches from the full corpus.}
  \Description{text}
  \label{fig:teaser}
\end{teaserfigure}

\received{20 February 2007}
\received[revised]{12 March 2009}
\received[accepted]{5 June 2009}

\maketitle

\section{Introduction}



Images, videos, and audio recordings have traditionally been understood as traces of events that occurred before a camera or microphone. Generative AI complicates this relationship between media and the events they appear to represent whereas content can now be entirely synthesized~\cite{fox2016selective, hong2025gaze}, partially synthesized and blended with human-captured material, or human-created but AI-edited in ways ranging from trivial (e.g., background removal) to substantive (e.g., identity-altering edits)~\cite{mazaheri2019skip, altay2024people}.

As generative functionality becomes integrated into phone cameras, creative applications, productivity software, and social-media platforms~\cite{key, metademolab, sun2025we}, the production of synthetic and AI-modified media is becoming part of routine content-creation workflows. As the boundaries between \textit{'real'} and \textit{'fake'} and between \textit{human-created}, \textit{AI-generated}, and \textit{hybrid} content become less perceptually apparent, users can no longer reliably infer how an artifact came to exist from its appearance alone. Making this \textit{provenance} (content origin information) legible therefore becomes an increasingly important challenge for interface design, particularly when it shapes how content is interpreted, trusted, or used~\cite{c2paprinciples, europa}. 



AI labels have emerged as a primary interface mechanism for making provenance visible to users, appearing in forms, ranging from textual disclosures and visual indicators to watermarks and embedded provenance metadata~\cite{googleDisclosuresLabels, tiktokAboutAIgenerated, fbLabelingAIGenerated}. Yet such representations do more than simply convey how content was produced, they can shape how the accompanying content is perceived. Prior work, for example, finds that labeling content as \textit{AI-generated} can reduce perceived accuracy, credibility, or authenticity, including when the underlying content is accurate or was not actually generated by AI~\cite{altay2024people}. Broad categories such as \textit{AI-generated} may also lead viewers to infer that AI produced most or all of an artifact, potentially obscuring human contribution and authorship~\cite{pennycook2020implied, kyi2025governance, eshraghian2020human, hua2024generative, sharma2026voice}. Thus, how content origin is represented not merely - whether it is disclosed rather it is an important interface-design decision.

This representational challenge is becoming increasingly concrete as provenance systems move toward standardized, visual forms of disclosure. The Coalition for Content Provenance and Authenticity (C2PA), for example, uses a progressive-disclosure model in which users first encounter a lightweight visual indicator before choosing whether to access richer provenance information in subsequent interaction~\cite{ContentAuthenticity}. This first layer occupies a distinctive position, it may be a user's initial and potentially only encounter with an artifact's provenance. Regulatory efforts are similarly beginning to introduce visual indicators for categories such as fully AI-generated and partially AI-modified content~\cite{europa}. Yet existing implementations draw on different visual vocabularies, including generic information symbols, AI-associated graphics such as sparkles, provenance-specific marks, and familiar interface metaphors.

Standardizing the presence of content origin, however, does not ensure that its meaning will be understood consistently. Prior HCI research demonstrates that icon comprehension depends on factors such as familiarity, concreteness, complexity, semantic distance, and learned conventions~\cite{isherwood2007icon, mcdougall2000exploring, schroder2008effects, collaud2022design}. Research on standardized privacy and security indicators provides a useful precedent: even widely deployed symbols can remain poorly understood and unnoticed by users~\cite{emami2020ask, habib2021toggles, felt2015improving, felt2016rethinking, bohme2011security, sunshine2009crying, bravo2010bridging}. The challenge, then, is not only to make provenance (content origin) visible, but to determine how different forms of provenance can be represented in ways that are meaningful to users. All the while, recent work on AI labeling has examined how predefined labels influence perceptions of credibility, authenticity, trust, and engagement~\cite{feng2023examining, gamage2025labeling, holtervennhoff2026s}. Such evaluations, however, generally begin \emph{after} a visual vocabulary has already been selected. Comparatively little is known about the visual representations people associate with human-created, AI-generated, and hybrid content. 

To establish an empirical basis for \revise{understanding and} designing \revise{concepts of} this \textbf{first visual layer} of provenance systems, we investigate how people 
conceptualize and visually represent human-created, AI-generated, and hybrid content. Specifically, we ask the following research questions:

\begin{enumerate}[label=\textbf{RQ\arabic*}, labelindent=0pt, leftmargin=*, align=left, nosep] 
   \item How do users online recognize, differentiate, and conceptualize between the origins of content from AI, human creation, and the spectrum between them?
    
    \item  What are the visual elements and symbols associated with AI, human, and human-AI artifacts that can be used to communicate provenance information
    ?
    
    \item 
    \revise{What shared and contested visual associations emerge around human and AI content creation, and what do they reveal about the opportunities and constraints for provenance icon design?}

   \end{enumerate}

Through a co-design workshop, we engaged $N=28$ participants in sketching, categorizing, and reflecting individually and in small groups to externalize their mental models of three provenance states: \textit{human-created}, \textit{human-AI-generated}, and \textit{AI-generated} content. Our approach is motivated by prior work showing that icon comprehension depends not only on perceptual properties, but also on the semantic relationship between a visual representation and its intended referent~\cite{isherwood2007icon}. Rather than beginning with designer-selected symbols and testing whether users can recover their intended meanings, we approach this mapping from the opposite direction: we provide the provenance referents and elicit the visual representations participants themselves associate with them. This allows us to identify recurring visual metaphors, points of convergence, and competing associations before a visual vocabulary is fixed.

\textbf{Findings.} 
Our synthesized 420 participants' icons and accompanying explanations show that human creation operates as a cognitive default, whereas human–AI content produces the greatest ambiguity in how origin boundaries are understood and represented. Participants reasoned about this boundary through competing notions of AI presence, proportion/effort, and entry point/control.

We characterize the recurring metaphors participants used to make otherwise intangible content origin states visible, including human bodies and identity cues, machines and robots, and data/machine-associated, collaboration symbols. We also find that visual convergence does not imply semantic convergence where participants could repeatedly recognize and produce the same symbol while disagreeing about what origin state it communicated.

Thus, we introduce visual convergence and semantic contestation as complementary dimensions for evaluating candidate icons and guiding standardization efforts that align with users’ mental models.


These findings provide an empirical foundation for designing provenance indicators that build on users' existing visual associations while identifying symbols whose ambiguity may undermine consistent interpretation.


\begin{figure*}[t]
\centering
\taxcard{Human-generated}{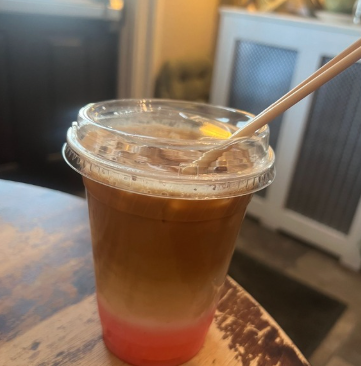}
  {Created entirely by humans without AI involvement.}
  {An iced-coffee photo taken with an iPhone.}
\hfill
\taxcard{Human--AI (Hybrid)}{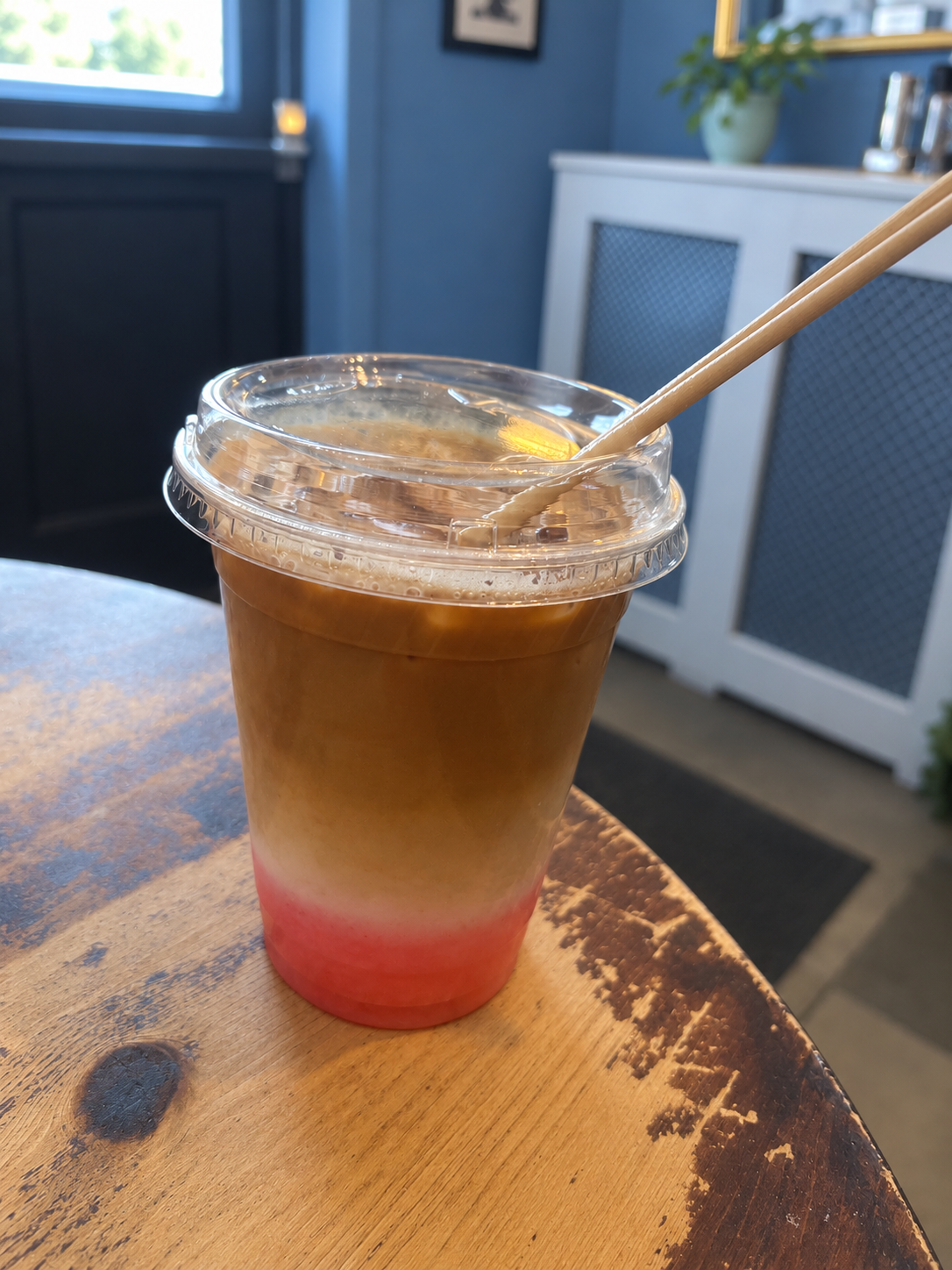}
  {Combines human-created material with AI-generated or processed elements.}
  {AI changes the wall color in a human-taken photo.}
\hfill
\taxcard{AI-generated}{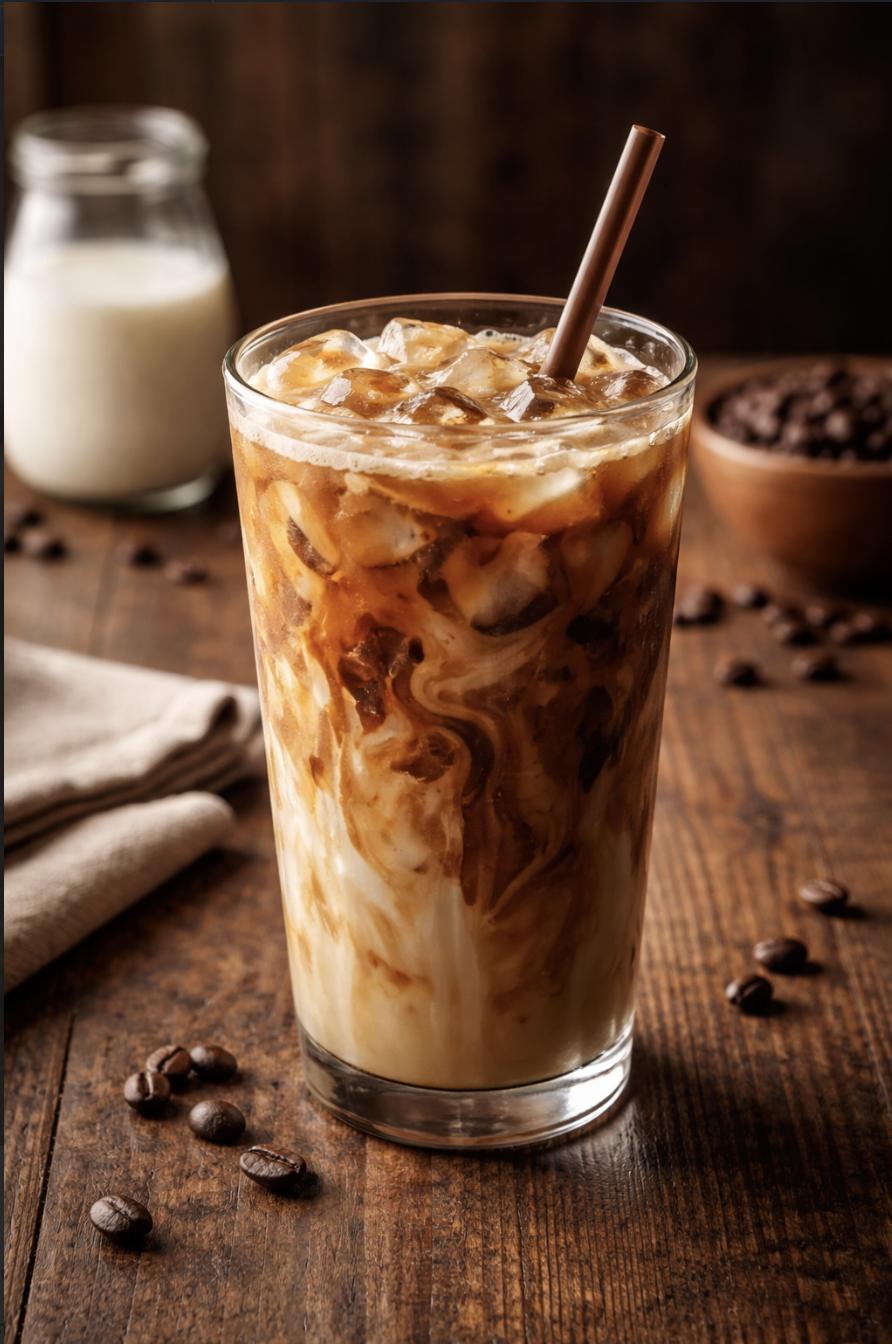}
  {Content generated by AI\revise{, through prompt but no other guiding contribution}..}
  {An iced-coffee image generated from a text prompt.}

\vspace{3pt}
\taxcard{AI-edited}{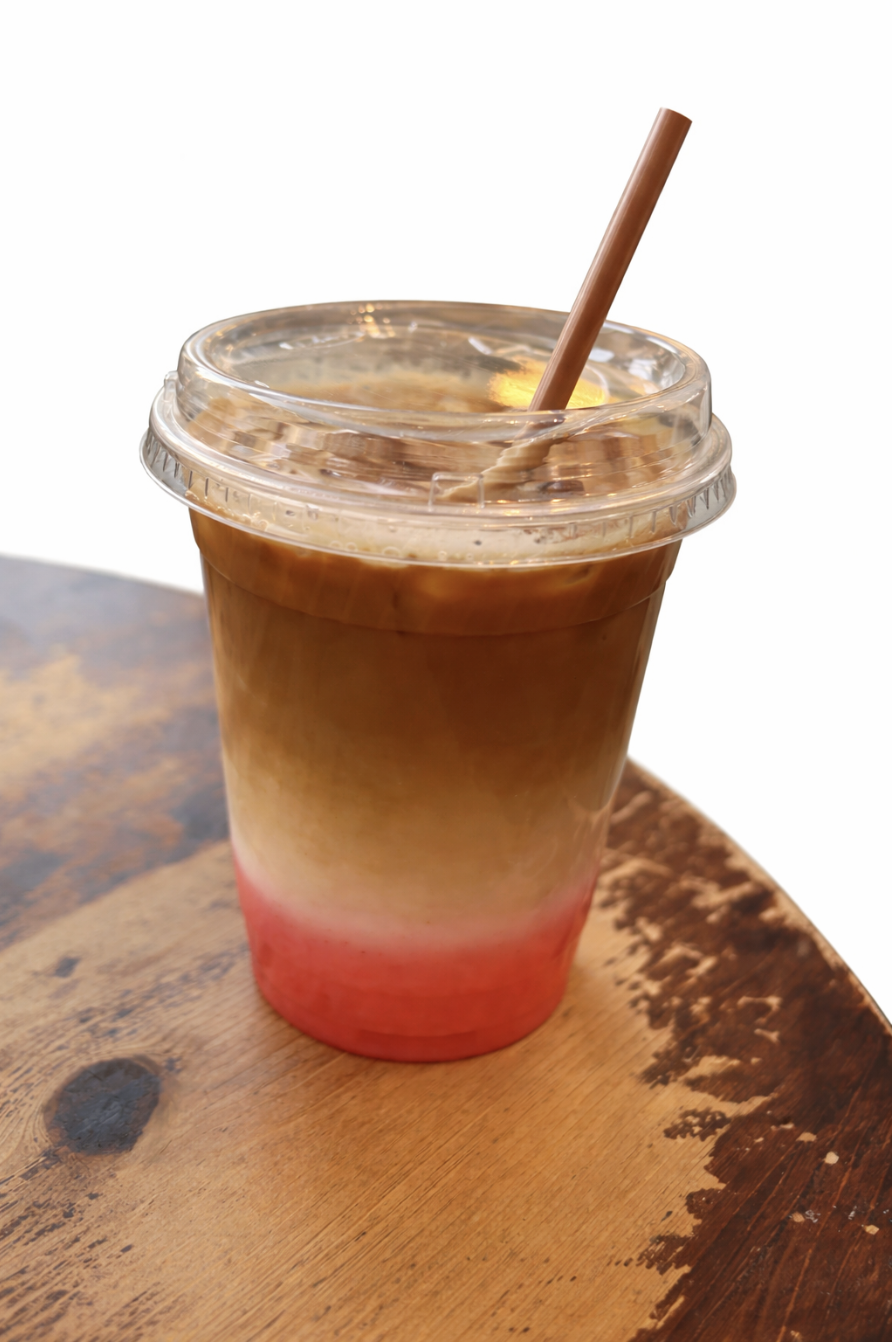}
  {AI alterations that retain human contribution and agency.}
  {AI removes the background.}
\hfill
\taxcard{AI-modified}{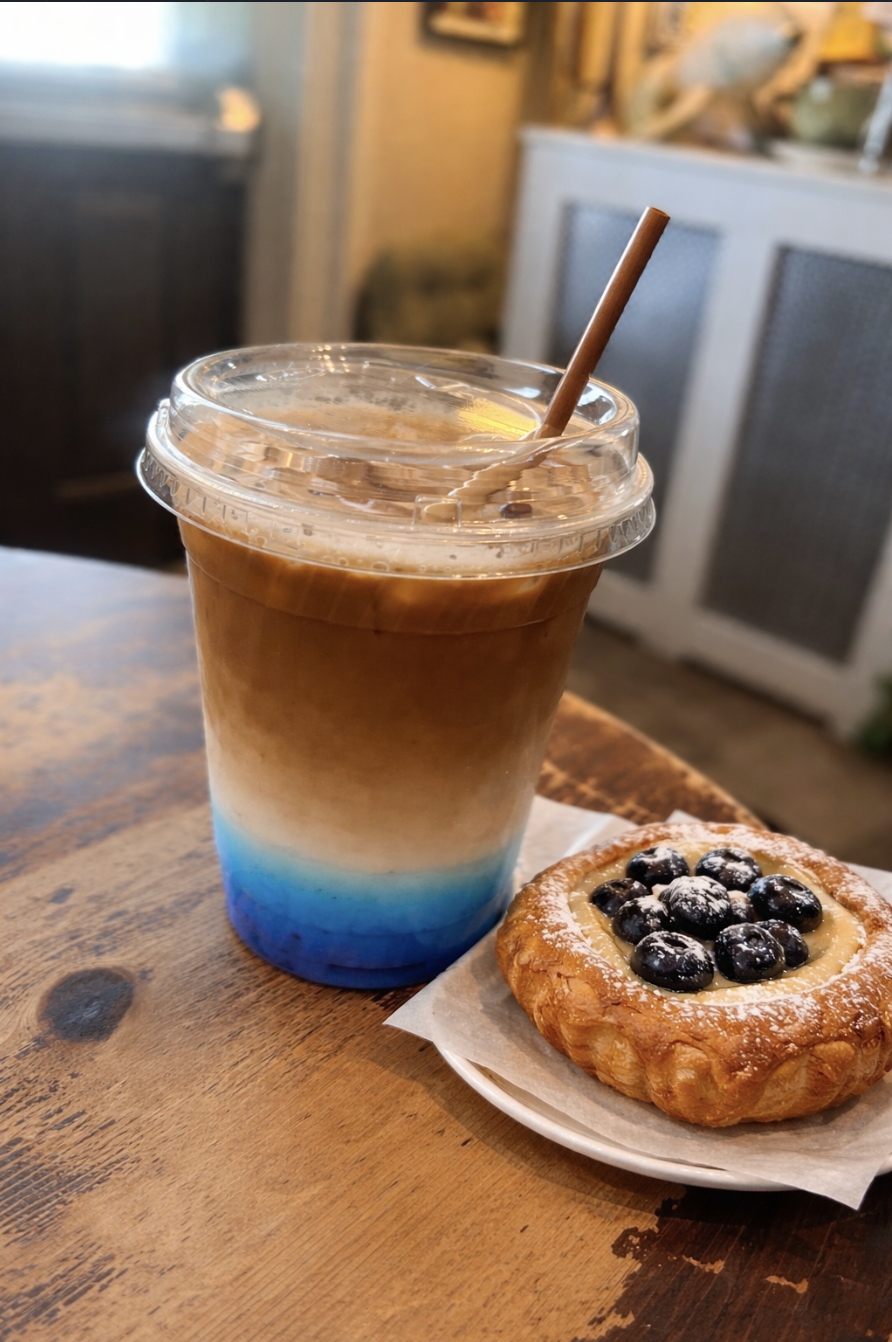}
  {AI-generated elements are added to or replace existing content (C2PA, 2026).}
  {AI adds a pastry to a photo.}
\hfill
\taxcard{AI-enhanced}{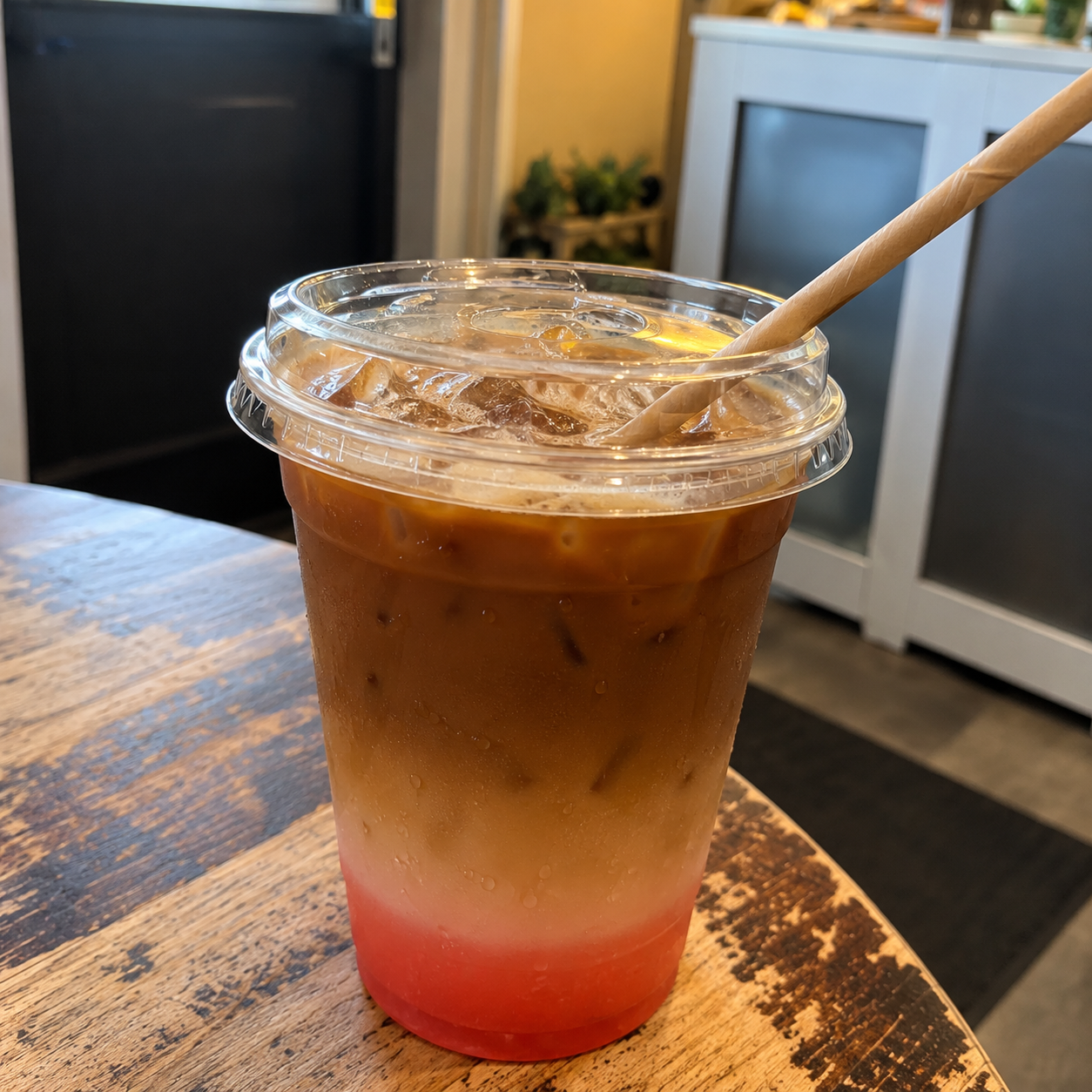}
  {Minor AI corrections while the main content remains intact (C2PA, 2026).}
  {AI improves lighting and sharpness.}

\vspace{-2pt}
\caption{\revise{Taxonomy of AI, human, and human--AI generated content.~\cite{gdprInfo, c2paprinciples}} 
}
\label{category}
\end{figure*}

\section{Related Work}
\label{related}
Our related work is organized into three sections that progressively motivate our study. First, defining the growing spectrum of AI involvement in digital content.
Second, Existing Approaches to AI Content Disclosure of how platforms, regulatory bodies, and standards such as C2PA currently communicate AI involvement through text labels, icons, and provenance mechanisms, highlighting inconsistencies in terminology, visibility, and visual representation \revise{and recent work on how users perception of current practices}. Third, 
\revise{Iconography, Semiology, and the Visual Langauge of Metaphors to explore} how familiarity, recognizability, and comprehension, 
\revise{shape the design} 
of \revise{first visual layer, traditionally} icons.

\subsection{Taxonomy of AI/Human Generated Content Mapping to Iconography} 
As generative AI becomes increasingly embedded in digital content creation, distinguishing human-generated, human-AI-generated, and AI-generated content requires understanding both the degree of AI involvement and how users perceive these categories.

\emph{AI-generated} remains an underspecified category for describing how AI contributes to content production. The term is used broadly and does not consistently distinguish between content produced entirely by AI and content in which AI contributes to only part of the production process~\cite{burrus2024unmasking}. \revise{The traditional assumption, even in cases were an output would be labeled as entirely AI-generated, is that there is still a prompt or an initializing of human input and that the human remains in complete control. While this remains true for chat based models, for argentic models, those that are multi-agent architectures that participate in strategic and interdependent decision-making, the line becomes even more complicated \cite{stundzig2026analogies}.} Related terms encode different degrees of human and AI involvement: \emph{AI-generated} attributes primary or complete responsibility for an artifact to AI, whereas \emph{AI-modified} indicates that human-created material remains part of the production process~\cite{jung2025ai}. Intermediate forms of human--AI production further differ in the nature and extent of AI involvement. Within modified content, AI involvement ranges from minor enhancements, such as blemish removal or color correction, to substantive changes, such as adding content or altering a person's expression~\cite{burrus2024unmasking}. These distinctions complicate attempts to collapse AI involvement into a single binary distinction between human-created and AI-generated content. Moreover, existing provenance frameworks consequently use different categories to characterize these production histories. C2PA, for example, distinguishes \emph{AI-edited} from \emph{AI-generated} content~\cite{c2paprinciples}. 
Figure~\ref{category} 
summarizes the categories and terminology used throughout this work. In this paper, we operationalize this space using three broad provenance states---\textit{Human-created}, \textit{Human--AI-generated}, and \textit{AI-generated}---representing human, hybrid, and fully AI-generated forms of content production. 

Distinguishing among provenance states, however, also raises a corresponding interface question: how are differences in human and AI contribution communicated to users?
How these distinctions are communicated is consequential because disclosure can shape users' interpretations beyond simply conveying an artifact's production history. Prior work finds that labeling content as \emph{AI-generated} can reduce perceived accuracy, credibility, or authenticity~\cite{burrus2024unmasking, altay2024people}. Terminology also shapes inferences about the production process: \emph{AI-generated} can attribute greater responsibility to AI, whereas \emph{AI-modified} preserves a stronger sense of human involvement~\cite{jung2025ai}. Recent work has consequently examined how AI labels affect judgments of authenticity, credibility, trust, and engagement~\cite{feng2023examining, gamage2025labeling, wittenberg2025labeling, moruzzi2025content}. 
These studies investigate how online users conceptualize the origin of content  from AI, human creation, and the spectrum between them, with a particular emphasis on the first layer of provenance interaction\footnote{In the C2PA (Coalition for Content Provenance and Authenticity) specification, Level 1 (L1) is the entry-point visual indicator that signals the presence of Content Credentials and their validation statu~\cite{c2paprinciples}} 
However, this work largely explore 
terminology and visual representation \revise{of how online users associate and represent different forms of human and AI involvement in communicating the provenance information} 

\subsubsection{User's Perception Towards AI-Generated Content}
The rapid progress of generative AI has enabled the development of text, images, audio, and video~\cite{po2024state}. While these tools offer creative and automation benefits, they also may lead to the creation and dissemination of deceptive content,such as deepfakes, which can raise political and social concerns \cite{farid2022creating}. To support users, platforms are increasingly introducing labels and indicators to \revise{support} users navigate content online. Recent work has increasingly discussed how to label AIGC and how these indicators influence users' judgments and interpretation of content~\cite{burrus2024unmasking, wittenberg2025labeling, gamage2025labeling}.  Existing work predominantly focus on whether one can recognize content as AI-generated~\cite{gamage2025labeling} or AI misinformation~\cite{holtervennhoff2026s}.  In a study examining viewers and creators' perceptions of content authenticity and AI labeling solutions, the authors emphasized that labels must align with viewers' mental models and information needs~\cite{burrus2024unmasking}. Research shows that labels shape users' beliefs about content, with label design affecting users' trust in the label~\cite{gamage2025labeling}.
Another related line of work focuses on whether provenance cues influence trust in visually deceptive media whether or not it was AI-made or altered such as heavy editing or subtly deceptive~\cite{feng2023examining, moruzzi2025content, sherman2021designing}. However,  A little is known about the mental representations people themselves use when asked to distinguish human creation, AI creation, and the space between them. Consequently, there is limited empirical grounding for deciding which concepts should occupy the increasingly important first visual
layer of provenance systems. 
\begin{table*}[t]
\caption{Icons for AI: company, regulatory, and standards proposals. 
}
\label{tab:outside-def}
\Description{Table listing AI-content icons used by companies, EU regulation, and the C2PA standard, with an explanation for each.}
\centering
\footnotesize
\setlength{\tabcolsep}{4pt}
\setlength{\explw}{\dimexpr\textwidth-2.5cm-1.2cm-4\tabcolsep\relax}
\begin{tabular}{@{}M{2.5cm} Z{1.2cm} M{\explw}@{}}
\toprule
\textbf{Entity} & \textbf{Icon} & \textbf{Explanation} \\
\midrule
\rowcolor{grouprow}\multicolumn{3}{@{}l}{\textbf{Companies}} \\
Meta (FB/IG/Threads)
 & \includegraphics[height=0.55cm]{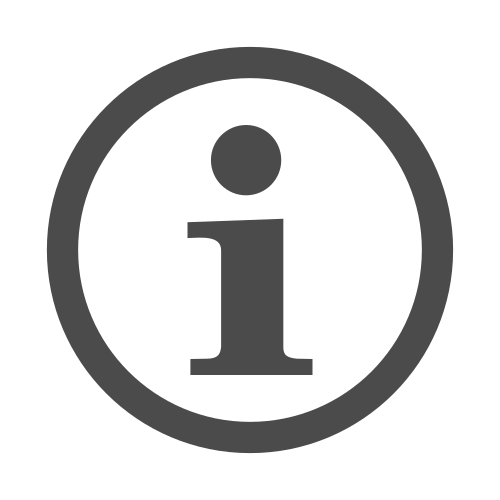}
 & C2PA Content Credentials; self-disclosure or partner-tool metadata (Google, OpenAI, MS, Adobe, Midjourney, Shutterstock). No on-post icon; text label ``AI info''; pop-up uses a generic info icon. \\
TikTok
 & \includegraphics[height=0.55cm]{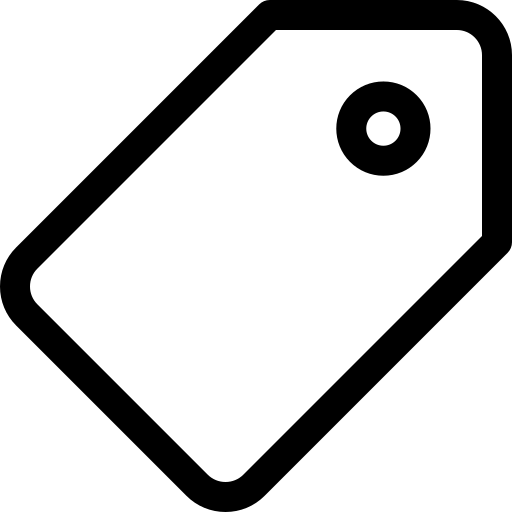}
 & Creator self-labels ``AI-generated.'' Tag icon appears only after the label phrase is clicked, so it is not visible by default. \\
YouTube
 & \includegraphics[height=0.55cm]{Images/meta_info.png}
 & C2PA Content Credentials flag fully AI-generated video, with signing-authority attribution. No icon; text label ``Altered or synthetic content.'' Required for real-person likeness, altered real footage, and realistic generated scenes. \\
Snapchat
 & \includegraphics[height=0.55cm]{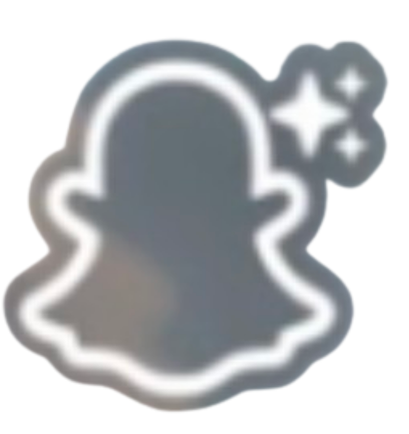}
 & Family of icons; a sparkle ($\ast$) embedded in a larger icon, standard across tech AI features. Sparkle + ghost denotes Snapchat's internal AI system on export. \\
LinkedIn
 & \includegraphics[height=0.55cm]{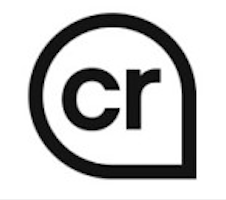}
 & Content Credentials icon embedded in the content itself; clicking it shows the credential and available metadata. \\
\rowcolor{grouprow}\multicolumn{3}{@{}l}{\textbf{Regulation}} \\
EU AI Act, Art.~50
 & \includegraphics[height=0.7cm]{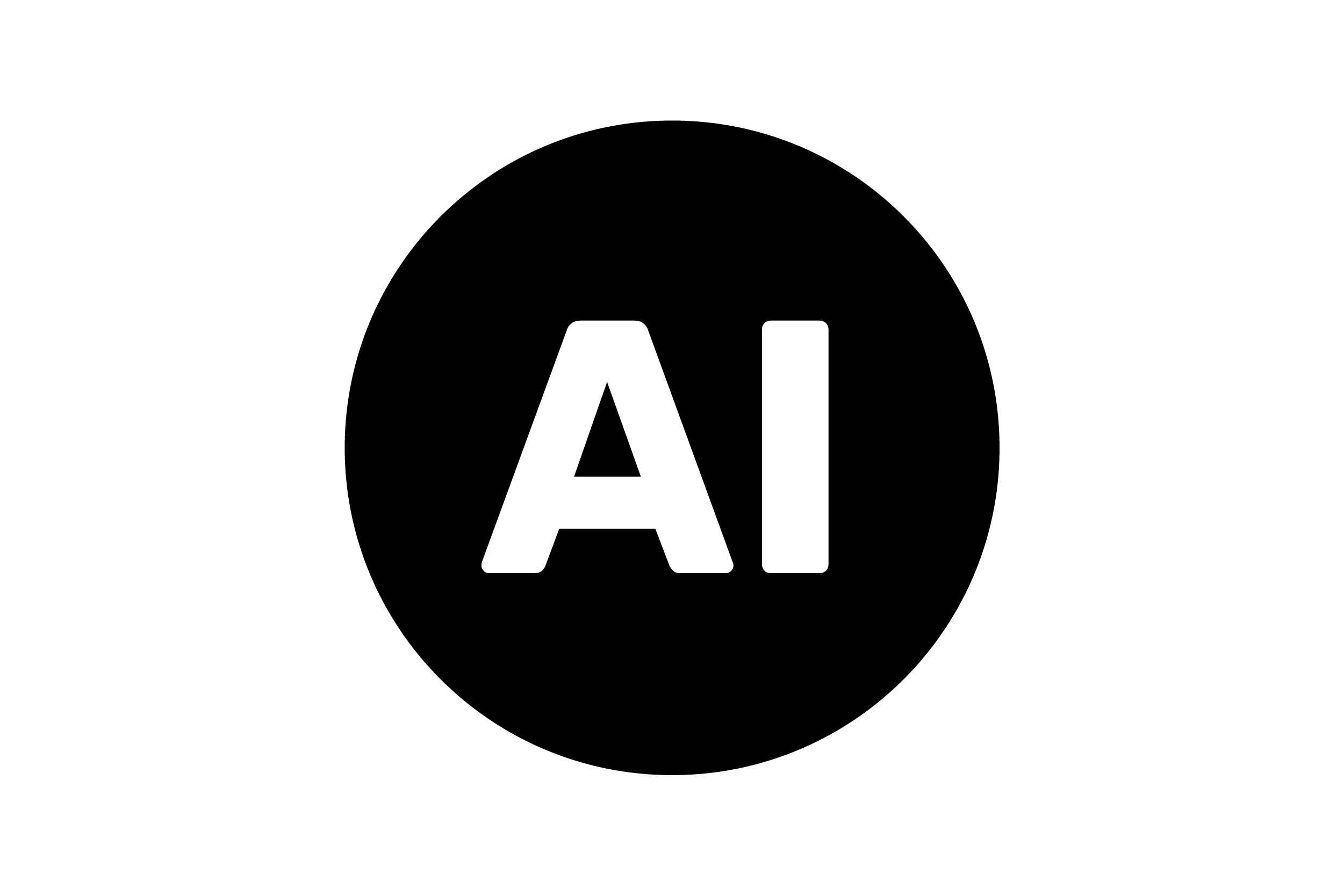}
 & Only mandated AI icon, for deepfakes and texts of public interest without human review; requires clear disclosure. Basic icon with ``AI'' in a circle; text ``AI-generated'' for content fully generated by AI with no human-created elements, and ``AI-modified'' for content partially modified with AI. \\
\rowcolor{grouprow}\multicolumn{3}{@{}l}{\textbf{Standard}} \\
C2PA
 & \includegraphics[height=0.55cm]{Images/linkedin_cr_icon.png}
 & Publishes the ``Content Credentials'' (Cr) icon and standard, adopted by Meta, YouTube, Google, OpenAI, MS, Adobe, Midjourney, and Shutterstock. The icon consists of the letters ``cr'' within a speech bubble. \\
\bottomrule
\end{tabular}
\end{table*}

\subsection{Existing Approaches to 
\& \revise{User Perception} \revise{of AI-Generated Content Disclosure.}}

Platforms, standards, and regulatory efforts have begun to address this question through labels, icons, and other provenance mechanisms (as presented in Table~\ref{tab:outside-def}). Yet, these approaches remain heterogeneous, varying in the categories they distinguish, the visual and textual cues they employ, and the visibility and information those cues provide.

\subsubsection{Platform Level Disclosure} AI-content disclosure currently relies on a patchwork of ad hoc, largely non-visual signals rather than a shared icon.  Meta adopted the C2PA Content Credentials standard with a on-content icon [widely known as info icon] to surface disclosure often alongside with text label ("AI info") that requires an additional tap to reach even a generic info glyph. While YouTube also now following similar trend with info icon for some content, those with photorealistic and meaningfully AI altered or generated content, for majority of the AI content including those that are unrealistic, animated, or slightly altered, YouTube provides the disclosure in the expanded description of the video \cite{teamImprovingAILabels}. TikTok goes a step further in obscuring the signal, its tag icon appears only after a user has already clicked through a text label, meaning the icon functions as a secondary confirmation rather than a primary cue. Snapchat foreground a consistent visual motif (the sparkle) incorporated into their feature specific disclosure methods.   
This inconsistently applied across a "family" of icons \revise{and visual label} whose variants are documented on a support page but never disambiguated in-app. The result is a landscape where the few icons that exist are either hidden behind interaction, inconsistently deployed, or subordinate to text which undermines the very affordances (speed, language-independence, low cognitive load) that motivate icon-based disclosure in the first place.

\subsubsection{Regulatory and Standardized Disclosure} \revise{\label{sec:related_regulatory}}
Regulatory approaches in the United States and European Union increasingly treat AI-content disclosure as a transparency mechanism, although they differ substantially in scope and standardization. \revise{The European Union, with the passing of the General Data Protection Regulation (GDPR) has positioned itself as forefront in technology regulations. While the GDPR does not address AI related iconography directly, it outline in Article 22 that subjects are not to be required to be decisions based solely on automatic processing, showing a precedent for requiring automated system transparency to some degree \cite{gdprInfo}. Building upon the impact of the GDPR, } 
Article 50 of the AI Act, applicable since August 2, 2026, requires providers of generative AI systems to support detection of AI-generated or manipulated content through machine-readable marking and requires deployers to clearly disclose~\cite{europa}. United States, by contrast, currently has a more fragmented and domain-specific approach. While \revise{the Federal Communications Commission (FCC)} 
proposed standardized on-air and political-file disclosures for AI-generated content in television and radio political advertisements to indicate that a message contains information generated wholly or partly by AI, other congressional proposals have sought human-facing labels for AI-generated content~\cite{fcc2024ai}. 
An emerging and prominent industry standard is Coalition for Content Provenance and Authenticity (C2PA) \cite{C2PAUserExperience}, which uses cryptographic hashes and signatures to ensure that any alteration to asset provenance can be detected.
C2PA defines four levels of progressive disclosure where
Layer 1 signals that provenance information is present and reflects its validation status with a lightweight icon in their unprompted design layer.

\subsubsection{User's Perception Towards AI-Generated Content Disclosure}
The rapid progress of generative AI has enabled the development of text, images, audio, and video~\cite{po2024state}.While these tools offer creative and automation benefits, they also may lead to the creation and dissemination of deceptive content,such as deepfakes, which can raise political and social concerns \cite{farid2022creating}. To support users, platforms are increasingly introducing labels and indicators to support users navigate content online. Recent work has increasingly discussed how to label AIGC and how these indicators influence users' judgments and interpretation of content~\cite{burrus2024unmasking, wittenberg2025labeling, gamage2025labeling}.  Existing work predominantly focus on whether one can recognize content as AI-generated~\cite{gamage2025labeling} or AI misinformation~\cite{holtervennhoff2026s}. In a study examining viewers and creators' perceptions of content authenticity and AI labeling solutions, the authors emphasized that labels must align with viewers' mental models and information needs~\cite{burrus2024unmasking, alzahrani2027cost}. Research shows that labels shape users' beliefs about content, with label design affecting users' trust in the label~\cite{gamage2025labeling}.
Another related line of work focuses on whether provenance cues influence trust in visually deceptive media whether or not it was AI-made or altered such as heavy editing or subtly deceptive~\cite{feng2023examining, moruzzi2025content, sherman2021designing}. However, a little is known about the mental representations people themselves use when asked to distinguish human creation, AI creation, and the space between them. Consequently, there is limited empirical grounding for deciding which concepts should occupy the increasingly important first visual
layer of provenance systems. 

\subsection{\revise{Iconography, Semiology, and the Visual Language of Metaphors}}
Visual indicators compress complex information into compact graphical forms, but their effectiveness depends on whether users interpret them as intended. \revise{For instance, visual icons have been used to communicate complex meanings through symbols to enable immediate recognition, limit reading, improve recall, and to aid in global, language agnostic understanding \cite{horton1996designing}. The usefulness of icons in the digital space are often examined through social semiotics, which a branch of semiotics that refers to signs as semiotic resources that are socially created and interpreted by the context they exist within \cite{van2005introducing}. 
Rather than having intrinsic meanings or fixed rules, semiotic resources are shaped by social systems and power relations
\cite{van2005introducing}. 
Thus, the relationship between form ad meaning in not inherent, but negotiated through interactions with the world~\cite{nias2026adinkra}. In the context of meaning making for AI involvement, there is still more interpretative flexibility as the standards and rules have not been formally codified across large social structures, see Section \ref{sec:related_regulatory}.} 

\revise{Visual framing is a multidimensional process that impacts sensory, affective, cognitive, and behavioral elements, which overlap and intercept each other. Visual framing is a sub-type of framing, which selects a narrative of perceived reality to communicate an idea \cite{geise2025effects}. It relies on parallel systems of heuristic processes that are time-bound, condense, and concrete, while being perceived near automatically and unconsciously. The processing speed of visuals is accelerated, as is the understand, though they demand higher levels of attention than text alone \cite{geise2025effects}. Visual language can be connected to the semiotic quality of tangibility and concreteness over the abstraction found in text. This can be specified along two axes, the semantic richness or the depiction, and level of detail, or visual complexity \cite{sun2026iconix}. Within semantic richness there is a tradeoff between stylistic appeal/consistency and clarity, access to constructed meaning has a higher barrier of contextual entry the more stylistic elements are included \cite{sun2026iconix}. Additionally there is an inverse relationship between representational and conceptual fidelity in visuals, with simplified icons representing greater generality and universality over specific instance \cite{sun2026iconix}.}

Prior HCI and visual-design research shows that 
\revise{visual} comprehension depends on properties including familiarity, complexity, and \emph{semantic distance}---the relationship between a visual representation and the concept it is intended to convey~\cite{isherwood2007icon, mcdougall1999measuring}. Recognition of a graphical form, therefore, does not necessarily imply shared understanding of its meaning. This distinction is particularly important for AI provenance, where concepts such as \emph{human-created}, \emph{human--AI-generated}, and \emph{AI-generated} describe production processes that may not be perceptually apparent in the resulting artifact. Familiar symbols such as sparkles, robots, or letters ``AI'' may evoke AI, but may not communicate whether AI was available, used during editing, or responsible for generating the artifact. Similar ambiguities have been documented for security and privacy literature where users may recognize familiar symbols without correctly understanding what they communicate or guarantee~\cite{felt2016rethinking, habib2021toggles}. Thus, standardization or familiarity alone does not ensure shared meaning.

Rather than beginning with predefined symbols and testing whether users recover their intended meanings, we approach this mapping from the opposite direction. We provide provenance concepts and elicit the visual representations participants associate with them. This allows us to identify recurring visual metaphors, points of convergence, and competing interpretations before a visual vocabulary is fixed.

Usable \revise{privacy and} security research provides particularly strong evidence that recognition and correct interpretation must be treated separately. Habib et al.'s visual design-space work, \revise{later adopted by the CCPA for the opt-out icon,} on privacy notices icon argues that \revise{visual icon support users grasp a concept at a glance, and they shape decisions by cueing what is at stake before any text is read}. This work also shows that effective visual presentation must account not only for what information is provided, but also for its timing and the user's interaction context~\cite{habib2021toggles}.
Browser security symbol offer historical analogy because they similarly compress technically complex information into a small visual signal~\cite{felt2016rethinking, windl2022privacy, von2022builds}. Their work emphasized that icon shape should communicate meaning independently of color and the problem was not simply whether assess if users recognize a padlock, for example, but what they believe the padlock guarantees and if they trust it. \revise{There is a passivity in the user interaction with prescriptive content label, disempowering them from making a proactive choice about content evaluation. Over time users making their own proactive choices can build trust in content seen, platforms hosting it, and the users own evaluatory abilities \cite{feng2023examining}. }This sense-making especially important for AI-generated content. An AI provenance indicator ideally should communicates a descriptive property \emph{how an artifact was produced} rather than prescribing whether that artifact should be believed. In this work, we explore this relationship between visual form and conceptual interpretation of content provenance.

\section{Method}
\label{method}

To investigate how people conceptualize and differentiate between AI-generated, human-generated, and mixed-origin content in online contexts, we conducted four \revise{two hour long} co-design workshops with (N = 28) participants. 
Through individual sketching, categorization, and both individual and group reflection activities, participants explored how they recognize, differentiate, and conceptualize the origins of online content across AI-generated, human-generated, and mixed human–AI content (RQ1). We further examined the visual elements and symbols participants associated with each of these forms of content and how these associations could inform icon-based representations of provenance (RQ2). \revise{Finally, we identify visual interpretations that reveal about opportunities and constraints for provenance icon design (RQ3).} 

\subsection{Participant Recruitment and Consent}
Participant recruitment occurred at a university in the United States through word-of-mouth, university email mailing lists, and local community outlet. \revise{There were practical limitations in the recruitment due to the in-person protocol.
Given that the co-design workshop required participants to travel to the study site and attend in person, we employed convenience sampling. This approach facilitated in-person sketching that support the novelty of sketches and discussion in person with rich data that could otherwise be missed~\cite{das2022tablets}. 
Furthermore, previous work indicated that digital tablet sketching did not necessarily lead to sketch novelty due to lack of opportunities for reflection and discussion
\cite{das2022tablets}.}
Recruitment materials described the purpose of the study as \textit{assisting in the design of icons to represent the spectrum of human and AI-generated material online}. During recruitment, interested participants completed a pre-screening survey to determine eligibility. Eligibility criteria required participants to be at least 18 years old and able to attend an in-person co-design workshop; eligibility was not determined based on demographic characteristics.

A total of $N=28$ participants took part in four in-person co-design workshops, with 7-10 participants in each session, respectively. 
Of the 28 participants, 17 identified as women and 11 as men. Most participants were 25–35 years old (\(n=16\)), followed by 18–24 (\(n=10\)) and 46–55 (\(n=2\)). Participants represented varied educational backgrounds, with master's degrees being the most commonly reported qualification. Professional backgrounds spanned engineering, information, cybersecurity, health, finance, communications, design, and other fields. Participants who reported their familiarity with AI tools on a five-point scale, familiarity was generally high ($M=3.88$), with ratings ranging from 2 to 5.

Participants were assigned to workshop sessions based on their recruitment round, with participants recruited during the same time period grouped into the same session. Four workshop sessions were conducted across four separate days. Two researchers were present at each session: one served as the facilitator and the other as a note-taker. All participants provided informed consent prior to participation. The study protocol was reviewed by the Institutional Review Board (IRB) and determined to be exempt under protocol. Participants were compensated with a \$30 gift card for the two-hour workshop upon completion of the exit survey.



\subsection{Design Workshop Procedure}

\subsubsection{Session Organization and Materials}
Participants were assigned to workshop sessions according to their recruitment round, with those recruited during the same time frame grouped into the same session. The four workshops were conducted on four separate days. Two researchers were present at each session, with one serving as the facilitator and the other as a note-taker. Participants were seated together at a long table and provided with sticky notes and marker pens for sketching. Pens were selected instead of pencils to support rapid ideation and discourage participants from focusing on perfecting individual sketches. The inability to erase encouraged participants to commit to an idea or move on to subsequent ideas, supporting a continued flow of ideation \cite{das2022tablets}.

\subsubsection{Grounding Presentation}
At the beginning of each workshop, participants viewed an \revise{approximately fifteen minutes total} 
introductory presentation that introduced to the study context and provided examples of real-world content involving partial or complete use of generative AI. \revise{This is supported by the literature on preparatory exercises for codesign through sensitizing activities, which raises a shared understanding or unified notion of the an algorithmic, such as AI, which has varying definitions even among the technically skilled, not to mention the general public \cite{alvarado2020foregrounding}. Additionally, when the real-world examples were shown, it encouraged participants to reflect on their own ability to discern provenance of media in relation to human - AI contribution, without directly asking about opinions or framing one mode of contribution as inherently superior \cite{jarke2024algorithmic}.}
The presentation also provided a brief overview of icons and basic principles of icon design\textcolor{red}. For example, the principle of \textit{coherence} principle was presented to establish a common foundation for participants with differing levels of prior design experience \cite{collaud2022design}. Facilitator also defined coherence which refers to the regularity and predictability of an icon's
visual form.~\cite{collaud2022design}. The facilitator emphasized that these principles were intended as guidelines rather than requirements and encouraged participants to prioritize their own interpretations and ideas; participants were encouraged to prioritize their own interpretations and use the presented principles only when they found them helpful.

\subsubsection{\revise{Elicitation}}To provide a common conceptual structure while preserving participants' own interpretations, we organized the decontextualized elicitation tasks
around three provenance states: \textit{Human-created}, \textit{Human--AI-generated}, and \textit{AI-generated} \cite{alvarado2020foregrounding} . \textit{Human-created} referred to content with no generative AI involvement, \textit{AI-generated} to content produced entirely through generative AI, and \textit{Human--AI-generated} to intermediate cases involving both human and generative AI contributions. We also provided illustrative subcategories and a \textit{``your own category''} option, allowing participants to introduce distinctions beyond the researcher-defined categories. \revise{In line with the literature on the topic, the facilitator did not provide an exhaustive direct description of any of the phenomena, rather they provided a starting place for creative generation \cite{alvarado2020foregrounding}.}


\subsubsection{Individual Icon Sketching}
During each elicitation tasks, 
participants completed three ten-minute sketching rounds corresponding to the Human-generated, Human-AI-Generated, and AI-generated categories. During each round, the corresponding category and potential subcategories were displayed as points of reference through text on slides. In the slide, we intentionally did not show examples of content on media or other platform to allow participants to approach the task open-endedly and conceptualize provenance (content origin) indicators independently of any particular content type, platform, or existing disclosure design. 

Participants could design for the broader category, a provided subcategory, or a subcategory of their own creation, allowing for interpretations beyond those defined by the research team. Participants were encouraged to generate multiple concepts, with one icon per sticky note, focusing on communicating ideas rather than producing polished designs. Additionally the facilitator said on the topic of text within the icons, \textit{"Only include textual elements within your icon sketches if you feel that the icon would not be as strong in conveying it's intended meaning without it"}. Participants were allowed to ask clarifying questions during sketching, though for the sub-category definitions, the facilitator encouraged participants to \textit{"create your own interpretation of what you think each phrase means, as they are there as starting points to spark your ideas for icons"}. The research team was more interested in hearing the explanation of their thought processes behind each interpretation or independently created sub-category and would ask participants to elaborate on their definitions if applicable. Figure~\ref{fig:workshop-process} illustrates the sketching activity.

\subsubsection{Individual Reflection} At the conclusion of each ten-minute sketching round, participants took turns reflecting on their designs. \revise{From this point forward, no changes were made to the sketches for each round. }Each participant selected one or more of their sketches to hold up and explain to the group. They were prompted to describe what they had drawn, what the icon was intended to represent, and the reasoning behind their design choices. For example, participants could explain why they selected a particular symbol or why they included, simplified, or omitted specific visual elements. The facilitator and note-taker asked follow-up questions when clarification or further explanation of a participant's interpretation or design decisions was needed.

\subsubsection{Sketch Categorization} 
\begin{figure*}[t]
\centering
\begin{subfigure}[b]{0.32\textwidth}
\centering
\includegraphics[width=\linewidth]{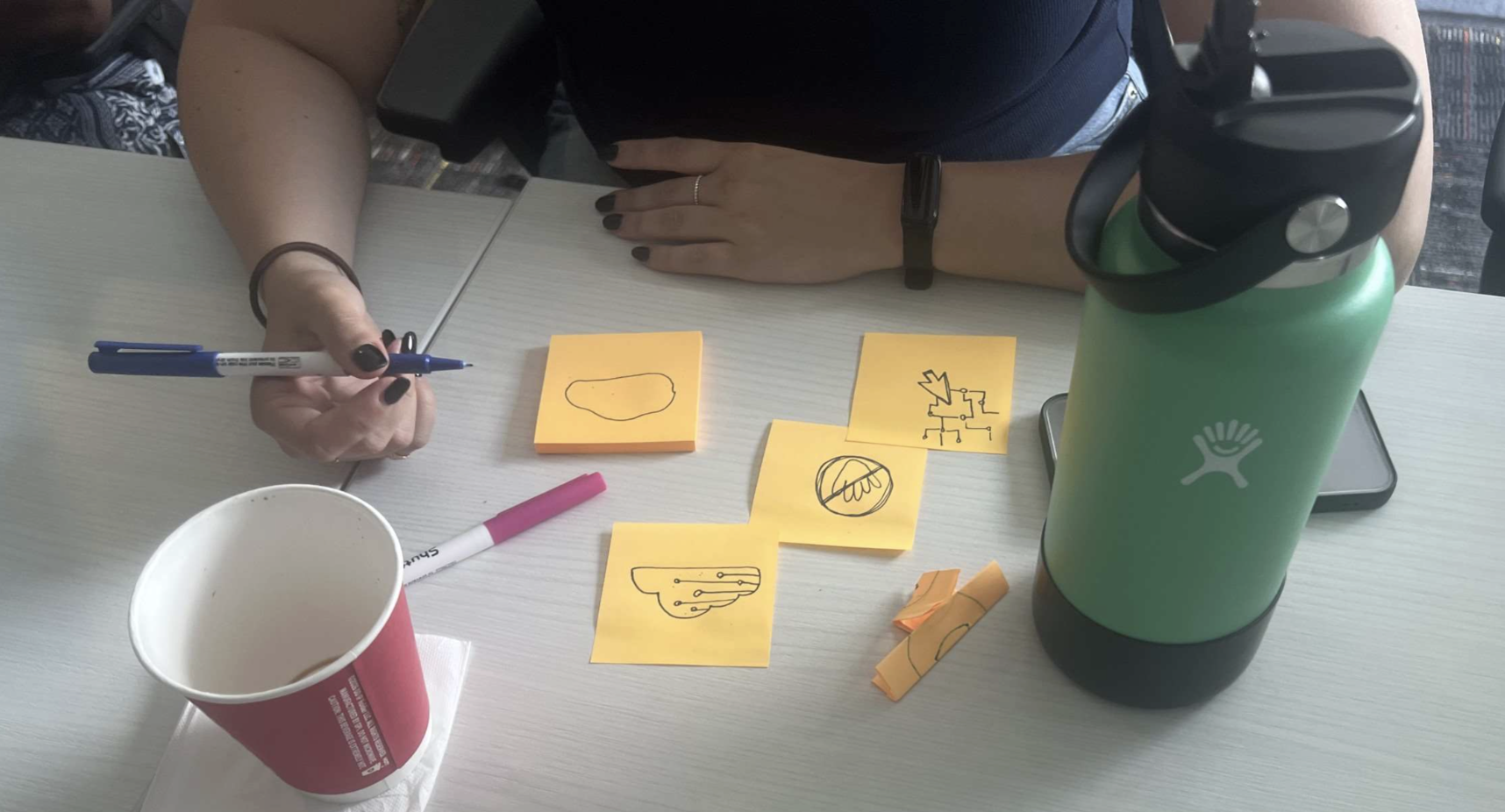}
\caption{Participant sketching an icon concept.}
\label{fig:sketching1}
\end{subfigure}
\hfill
\begin{subfigure}[b]{0.32\textwidth}
\centering
\includegraphics[width=\linewidth]{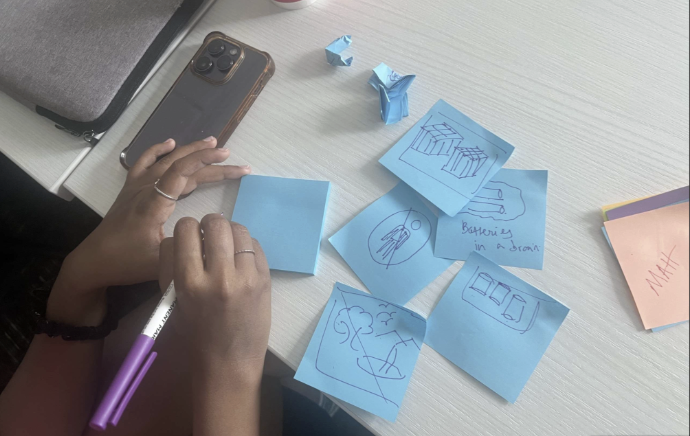}
\caption{Participant developing an icon concept.}
\label{fig:sketching2}
\end{subfigure}
\hfill
\begin{subfigure}[b]{0.32\textwidth}
\centering
\includegraphics[width=\linewidth]{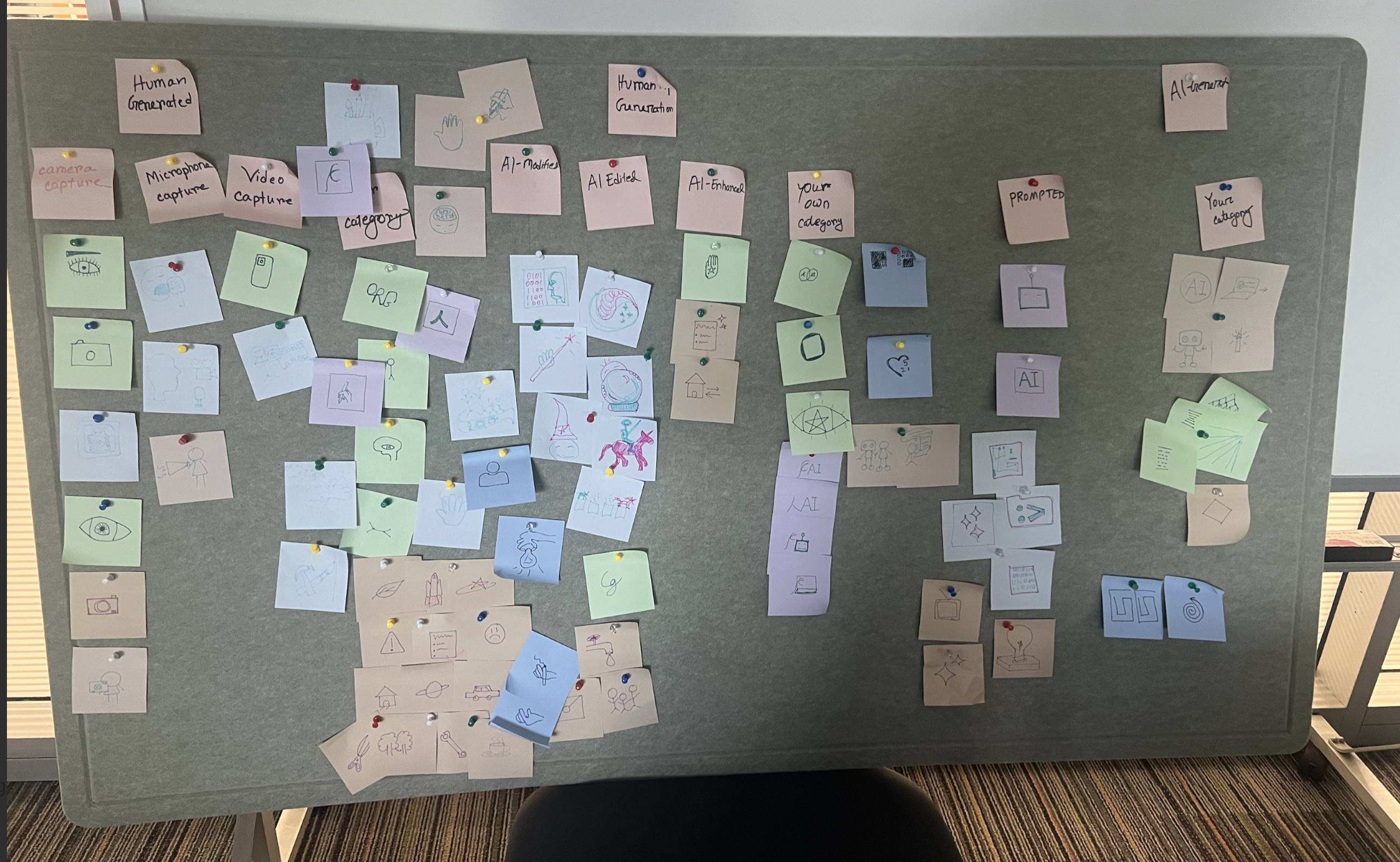}
\caption{Completed categorization board.}
\label{fig:final-icons}
\end{subfigure}

\caption{Co-design workshop process. Participants generated icon concepts during the sketching activity (a--b) and placed their completed sketches on the shared categorization board (c).}
\label{fig:workshop-process}

\end{figure*}

Following their individual reflection, participants placed all of their sketches from the round onto a shared pin board. The board was organized according to the three broader provenance categories and their respective subcategories, mirroring the categories presented during the sketching activity (Figure~\ref{fig:workshop-process}). Space was also provided for participant-created categories. Participants determined where they felt each of their own sketches best fit and placed them on the board accordingly. This process was repeated following each of the three sketching rounds, resulting in a shared board containing the group's sketches and their participant-assigned categorizations. \revise{In total, the individual reflection and sketch categorization portions took up to twenty minutes per category.}



\subsubsection{Group Reflection}

After all three rounds of sketching, individual reflection, and categorization were completed, participants took part in a closing group discussion. The completed categorization board remained visible and served as a shared reference. Participants were prompted to compare the group's designs, discuss similarities and differences in their visual approaches, and reflect on their experiences during the sketching process. They were also encouraged to explain their category and subcategory choices, including why they included or omitted particular concepts and how they approached any categories they created themselves.

Unlike the individual reflections, the group reflection was conversational, allowing participants to respond to and ask questions of one another. The facilitator and note-taker asked follow-up questions as needed to clarify participants' interpretations and design decisions.   

\subsection{Data Collection}

Data collected during the workshops consisted of participant-generated icon sketches and their assigned categorizations, audio recordings of individual and group reflections, researcher notes, photographs of workshop artifacts, and exit survey responses. Each participant was assigned an identifier in the format P\# and a unique color of sticky notes, allowing sketches, verbal responses, and other collected materials to be associated with the same participant without using their name.

Individual and group reflections were audio recorded. Participants stated their participant number before speaking and were instructed to refer to other participants by their assigned numbers rather than by name. During each session, the note-taker documented central topics, questions, and observations arising from participants' discussions. Participant-generated sketches and their placements on the categorization board were retained as data. The completed boards were photographed at the end of each workshop to preserve participants' category and subcategory placements. Additional photographs documented the workshop activities and artifacts, with photographs framed to avoid capturing participants' faces.

Audio recordings of the reflections following each sketching round were transcribed using institute approved software. Author 1 reviewed the resulting transcripts for accuracy and labeled each speaker using their assigned participant number. Following each workshop, the sticky-note sketches were photographed and isolated into individual icon images, which were organized by workshop session and participant. Icons were linked to participants using a reference photograph taken before the sticky notes were distributed, documenting the sticky-note color assigned to each participant 
. As the available number of sticky-note colors was limited, some colors were reused across workshops; these were differentiated by workshop session, such that each combination of session and sticky-note color corresponded to a unique participant.

Following each workshop, participants completed an exit survey that collected their participant numbers, demographic information: age range, gender identity, ethnic background, educational / professional background and perceptual familiarity with AI and terms introduced. 

\subsection{Data Analysis}
\begin{figure*}[h]
    \centering
    \includegraphics[width=\textwidth]{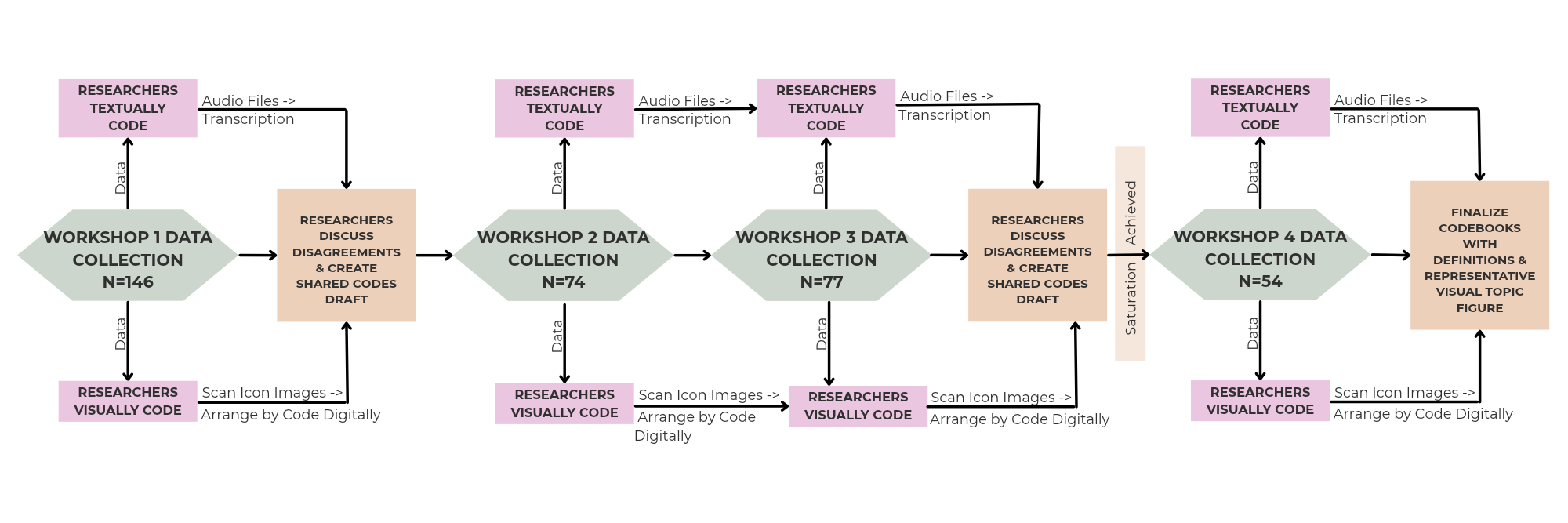}
    \caption{\revise{The flow of coding between the four workshops of data collection, with (N) representing the number of icons created in each workshop.}}
    \label{fig:process flow}
\end{figure*}

Our analysis examined participants' icon sketches alongside their verbal reflections and category placements to understand both the visual representations they produced and the reasoning underlying those representations. 
\revise{We adopted an inductive approach informed by grounded theory principles, beginning with open coding to identify recurring concepts, visual associations, and interpretive patterns across the data ~\cite{charmaz2006constructing}.} \revise{Our coding process was collaborative and reflexive which involved multiple rounds of discussion in which we revisited the data, examined alternative interpretations, and refined our analytical categories
}\cite{mcdonald2019reliability}. 
This process led us to the creation of a finalized codebook with definitions. 
\revise{In essence, while the two were examined independently of each other, when creating the presentation of the findings, the textual analysis provided insight into the intent behind visual choices made in the icon sketches.} 
\subsubsection{\revise{Inductive Sketch Coding}}
\revise{Two researchers began by independently coded all of the visual data (the individual icons drawn on sticky notes) from first workshop. Independent coding included taking all the individual sketch images together, regardless of initial participant placement in the three broad categories. An overview of the process flow of how sketch coding fit into data collection and textual coding is shown in Figure \ref{fig:process flow}. Each researcher than separated, sorted, and synthesized the data into categories based on observed visual elements \cite{charmaz2006constructing}. Afterwards, a researcher created a condensed digital grouping sketch of a representative set of the icon to show the coding bunching and the areas of overlap, as some icons fell under multiple codes. Codes are represented primarily as visual grouping with textual labels. It is then that the comparative elements are assessed between two researchers. It is at the points of disagreement that additional reflection is prompted and the codebook is further refined \cite{mcdonald2019reliability}. Extra attention was paid to additional inclusion or exclusion, as well as disagreements that are in direct contrast and cannot co-exist. Inclusions were added to a combined codebook, as until all the data was collected the iterative codebook was primarily additive, while points of oppositional disagreement were discussed until consensus is reached. It was after all rounds of data collection were completed that the codes were written agreed upon definitions in text describing the visual categories and boundaries, establishing the organization of sub-categories. Originally the two researchers did this separately as well, then coming together for agreement consensus creation and formalization. This consists of a focus in understanding the groups of the codes themselves, not solely the data images as in the previous cumulative stages.   }

\subsubsection{Inductive Textual Coding}
Two researchers performed an initial open (inductive) coding across the discussion transcript textual coding consisted of manual review with an initial code name, brief description, and  quote. After the initial independent coding, the two researchers conducted two rounds \revise{during data collection and one round to finalize post data collection} of collaborative codebook development, \revise{see Figure \ref{fig:process flow}}. This includes, included presenting their codes, addressing points of difference and convergence in interpretation. As data from subsequent workshops were collected, the researchers repeated this process and finalized the codebook. \revise{As new data collection complete, researchers then applied the codebook to the rest of the data. Then, they categorize codes into sub-categories and then themes to address the research questions (Table~\ref{tab:textual-codebook}).} 

\subsubsection{\revise{Saturation}}
\revise{
In our data collection process, saturation was achieved after the third in-person co-design workshop. No new codes were added to the textual or visual categories 
\cite{saunders2018saturation}. To verify this, one additional workshop session was held, though there as well codes were only revised into sub-codes or definitions were adjusted. To clarify, while individual sketches may have had differences the way participants drew the lines and shapes that made them up, the existing codes captured the new sketch data and the accompanying verbal explanations. }


\section{RQ1: Conceptualizing Content Origin: AI, Human, and the Space Between}
\subsection{Human Origin is the Cognitive Default, AI as the Exception}
As generative AI is a new technology, its existence and presence in online platforms was perceived by the participants as an exception to expectation. 
Beyond human creation as a default assumption, participants expressed that human creation should be centered, as P21 said, \textit{``I kind of like the idea of not having to verify that I am human. Like, not obviously [that] we are verifying that this is human generated, but human should be the standard''}, displaying resistance at having to label human creations. This was echoed on the other side, where participants disagreed with the need for at minimum three categories, P1 stated, \textit{"I think going with one symbol or icon for just AI or for just human generated, preferably AI would be nice. Just to say this is AI generated, or AI was involved in the production of this content, and we don't need to categorize it"}. The labeling and therefore othering of AI works regardless of proportion of contribution sources was brought up in discussion sections, with P5 and P6 immediately agreeing with P1 on the basis of simplifying label definitions. However, not all participants agreed, such as P4 pushing back on the simplification of categories to only two, \textit{"I don't know how much having a universal symbol would be helpful because we will see it everywhere. There would be a lot of gray area. because [in the future] 100\% will have some form of AI. The question will be how much AI. The content difference, AI or not AI, like AI or human"}. 

\subsection{The Space Between: Collaboration as the Least Resolved Category}
\begin{figure}
     \begin{subfigure}[h]{0.2\textwidth}
         \includegraphics[width=\textwidth]{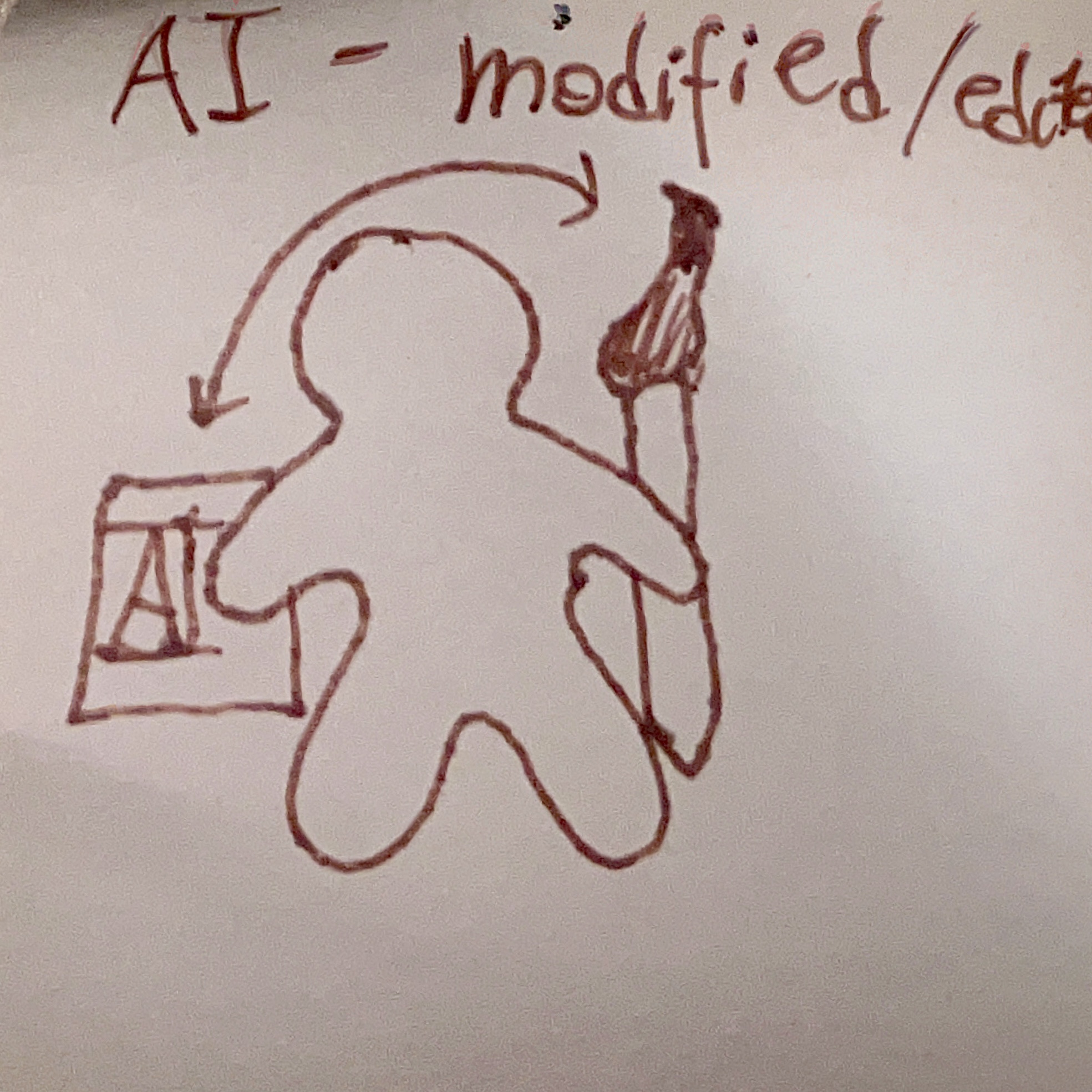}
         \caption{P9's Human-AI generated icon: AI-modified}
         \label{fig:P9_modified}
     \end{subfigure}
     \begin{subfigure}[h]{0.2\textwidth}
         \includegraphics[width=\textwidth]{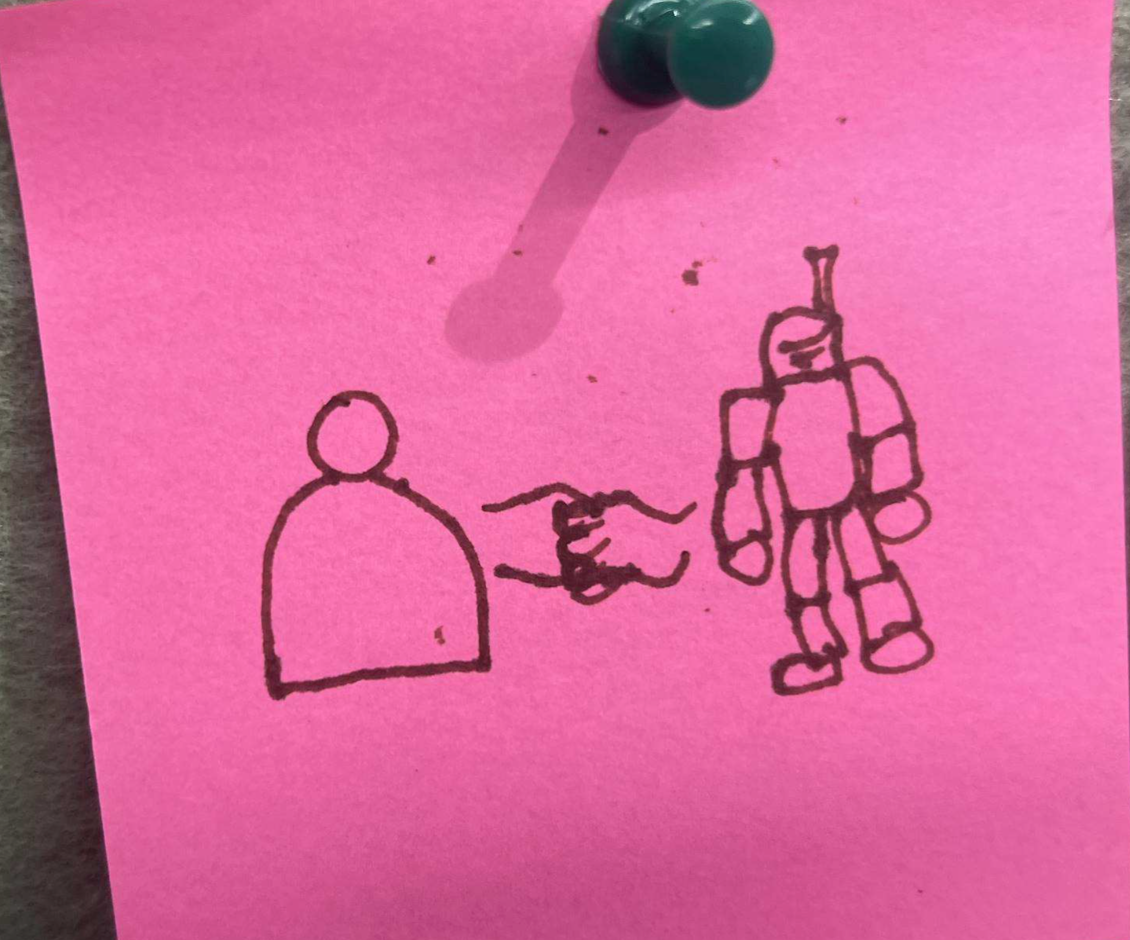}
         \caption{P5's Human-AI generated icon: robot and human shaking hands}
         \label{fig:P5_ai-human_handshake}    
     \end{subfigure}
     \begin{subfigure}[h]{0.2\textwidth}
         \includegraphics[width=\textwidth]{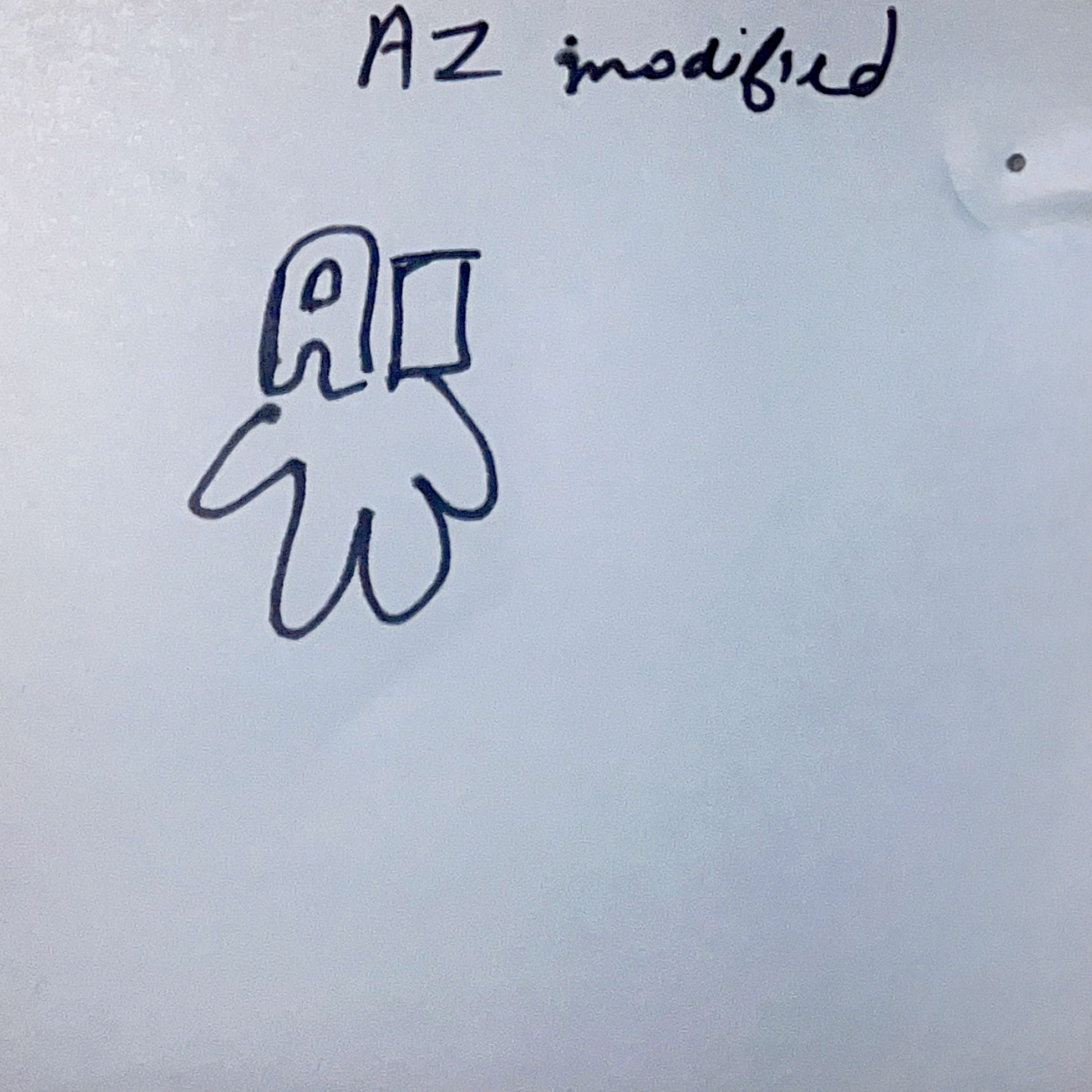}
         \caption{P14's Human-AI generated icon: AI text replacing human head}
         \label{fig:P14_ai-head}
    \end{subfigure}
    \begin{subfigure}[h]{0.2\textwidth}
         \includegraphics[width=\textwidth]{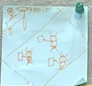}
         \caption{P27's Human-AI generated icon: human instructing AI agents}
         \label{fig:P27_human-ai_instructor}
    \end{subfigure}
        \caption{Human and AI collaboration, merging and collaboration}
        \label{fig:ai_edited_modified}
\end{figure}
The Human-AI-generated category was the most ambiguous and most variable in both the conception of its boundary and the visual elements utilized. The most straightforward depiction included a figure of a human and a tangible depiction of 'AI'. Generally, this took the form of a robot, which was either shown in collaboration with the human figure, such as in P5's icon depicting a human and robot shaking hands (see Figure \ref{fig:P5_ai-human_handshake}), but it could also pass through physical boundaries, directing merging the two as in P14's icon (see Figure \ref{fig:P14_ai-head}). 

In addition to the multiple perspectives surrounding the number of icon categories, there was also time in the discussion devoted to how to divide up the spectrum between entirely human generation and the level of AI involvement. Some participants did not see any difference between the example sub-categories nor did they find it necessary to make their own, P1 said, \textit{"in my opinion, AI modified, AI edited, and AI enhanced are the same categories because that's the purpose of AI. Its its goal is to help us to improve something by modifying or editing it. So I don't see a big difference across these categories"}. While others found meaningful differences between some sub-categories while viewing others as indistinguishable, as P9 said, \textit{"modified and edited are pretty much the same... Well, enhance is a little bit different because enhance is like okay, you are modifying something to make it better"}, highlighting the positive connotation being the separating factor, unlike P1 who applied that positive connotation to AI involvement in general. P22 questioned the assumptions about the order of human versus AI contribution, while revealing her thoughts that there is a bias in considering human input first, \textit{"Like we don't know where the AI input is coming in at what step, and I think in this whole concept, we often miss that some things are AI generated and then humans make the modification, as opposed to the other way around."} This is line of thought is reflected in P27's icon, where the human is shown to be commanding small robotic figures which are stand-ins for AI agents (see Figure \ref{fig:P27_human-ai_instructor}).

\subsection{Origin Inferred Though Quantification of Contribution \& Effort}
\begin{figure}
     \begin{subfigure}[h]{0.2\textwidth}
         \includegraphics[width=\textwidth]{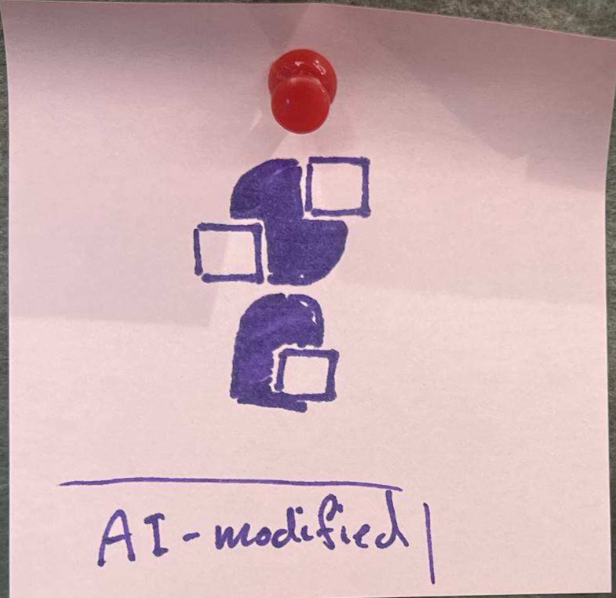}
         \caption{P3's Human-AI generated icon: AI-modified}
         \label{fig:P3_ai_modified}
     \end{subfigure}
     \begin{subfigure}[h]{0.2\textwidth}
         \includegraphics[width=\textwidth]{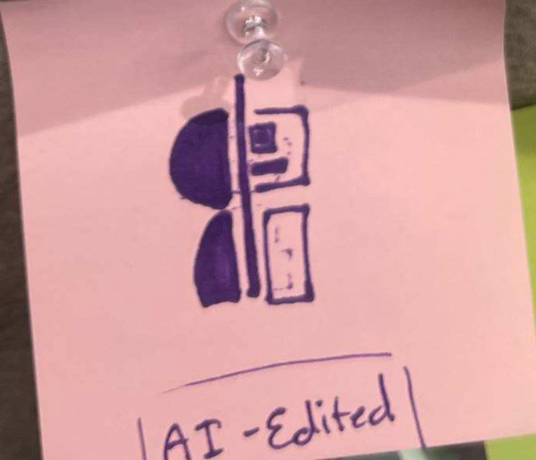}
         \caption{P3's Human-AI generated icon: AI-edited}
         \label{fig:P3_ai-edited}
     \end{subfigure}
     \begin{subfigure}[h]{0.2\textwidth}
         \includegraphics[width=\textwidth]{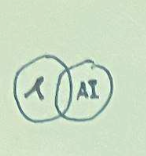}
         \caption{P10's Human-AI generated icon: Venn Diagram}
         \label{fig:P10_venn_diagram}
     \end{subfigure}
     \begin{subfigure}[h]{0.2\textwidth}
         \includegraphics[width=\textwidth]{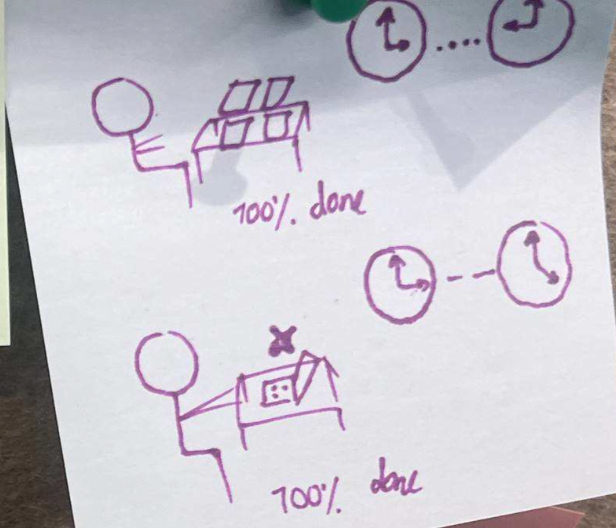}
         \caption{P2's Human-AI generated icon: Time Banking / Percentages}
         \label{fig:P2_time_percent}
     \end{subfigure}
        \caption{Human and AI collaboration, front-end visual representation of ideas of back-end quantification}
        \label{fig:ai_edited_modified}
\end{figure}
Within the task of conceptualizing the differences in content origin and contribution, the participants frequently reached for methods of quantifying as means of distinction. Conceptualizing the differences in percentages helped participants translated distinctions into visual icons. P3 commented on the difference between the sub-categories of Human-AI generation, AI-modified and AI-edited, \textit{"I kind of interpreted it as like the differences and like maybe a percentage of how much the image was changed"}, indicating her quantification effort was based on final output contribution. P3 elaborated that the percentage change would be decided on the backend, and that the icon (see Figure \ref{fig:ai_edited_modified} would change depending on the threshold. No specific numerical range was given, only that the sub-category AI-modified would be \textit{it's more like little tweaks, like maybe like less than half, or just like maybe maybe like 10\%"} and AI-edited would be \textit{"like maybe like a 50-50"}. 
Final output contribution was not the only way that percentages were incorporated, P8 used two different patterns assigned to human input in opposition to AI input.

Beyond pure percentages, P26 used time as a metaphor to attempt to differentiate something more ambiguous, the effort contributed by each actor to the creation of the final product, not simply just the proportion of the final output. P26 said, \textit{"it would be like how much effort you put in ... Maybe if it's zero, like it's 100\% AI, and then we could do it on a scale like out of a minute. So then, if it's 60, then it's 100\% human, and then like anything in between zero to 60 is like you you can visualize if it's like 30 seconds"}. P2 also used the concept of time in their quantification, however, she centered her use of it on the amount of time reduced between a human doing a task as opposed to the utilization  of AI for that task, \textit{"for example if you use the AI you can your work will be done in one hour but if you don't use it can be take for six hours"} . P10 used a Venn Diagram to show proportion and overlap between human and AI contribution (\revise{Figure \ref{fig:P10_venn_diagram}}), without direct values or percentages, showing a lean towards proportionality visualization without committing entirely to quantification \revise{ through as concrete of a system as the numerical examples described above}. 
However, there were still participants who in the discussion expressed doubt over the value of quantification. 
As P21 had concerns about over-complicating the icons stating, \textit{"I'm not sure it actually matters the degree because that again is like I'm always gonna go more like simple over detail"}. In essence, valuing understandability and clarity of visual communication over the icons being attached to a quantification schema. 

\section{RQ2: Visual Vocabulary for Communicating Content Origin}
\subsection{Depicting Human-ness: the Body, the Mind, and the Heart}

The depiction of human creation across the workshops ranged from concrete sketches of the physical form to more abstract depictions of human contribution. The depiction of the physical form can range in detail and specificity, from the whole body, individual parts, and combinations of body parts.

\begin{figure}[!t]
     \begin{subfigure}[h]{0.13\textwidth}
         \includegraphics[width=\textwidth]{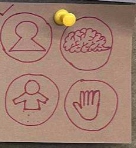}
         \caption{P17's Human generated icons: profile, brain, upper body, hand}
         \label{fig:many_human_icons_P17}
     \end{subfigure}
     \begin{subfigure}[h]{0.13\textwidth}
         \includegraphics[width=\textwidth]{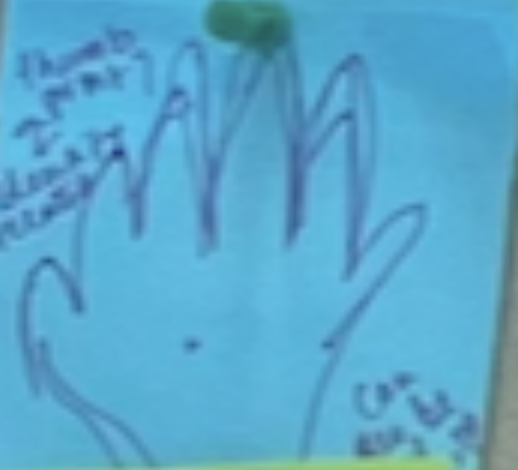}
         \caption{P22's Human generated icon: hand and thumbprint}
         \label{fig:thumbprint_P22}
     \end{subfigure}
     \begin{subfigure}[h]{0.13\textwidth}
         \includegraphics[width=\textwidth]{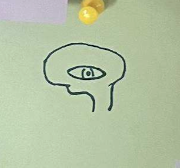}
         \caption{P10's Human-generated icon: eye within a brain}
         \label{fig:brain_eye_P10}
     \end{subfigure}
     \begin{subfigure}[h]{0.13\textwidth}
         \includegraphics[width=\textwidth]{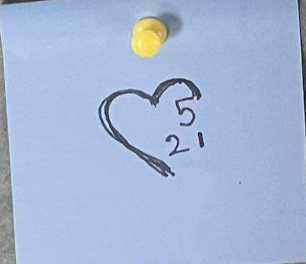}
         \caption{P8's Human-AI generated icon: heart and numbers}
         \label{fig:heart_number_P8}
     \end{subfigure}
     \begin{subfigure}[h]{0.13\textwidth}
         \includegraphics[width=\textwidth]{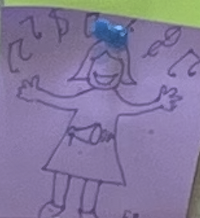}
         \caption{P23's Human-generated icon: human generated audio icon}
         \label{fig:human_singing_p23}
     \end{subfigure}
     \begin{subfigure}[h]{0.13\textwidth}
         \includegraphics[width=\textwidth]{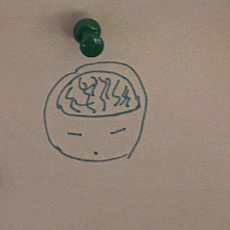}
         \caption{P11's Human-generated icon: human face and brain}
         \label{fig:face_brain_p11}
     \end{subfigure}
     \begin{subfigure}[h]{0.13\textwidth}
         \includegraphics[width=\textwidth]{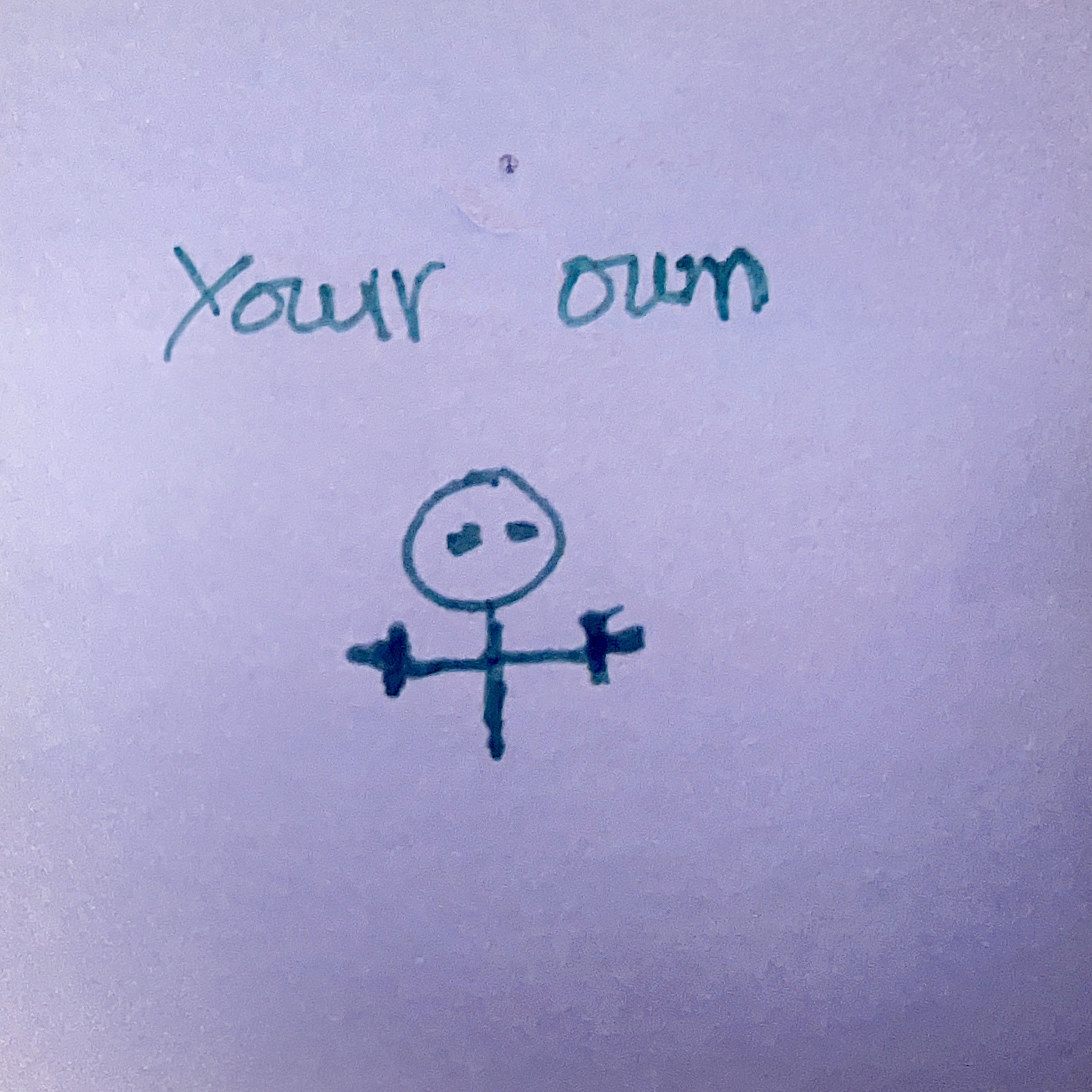}
         \caption{P16's Human-generated icon: human figure}
         \label{fig:human_figure_p16}
     \end{subfigure}
        \caption{Human representations in icon sketches: \revise{Body, hand, Mind, Brain, Heart}}
        \label{fig:ai_sparkle}
\end{figure}

The use of the whole human body was a common symbol for humanity or human contribution 
in totality or as part of a larger icon, across both Human-generated and Human-AI generated (Figure \ref{fig:human_figure_p16}. P21 said, \textit{"I was really thinking about keeping it to the physical body. So the ones that made the most sense, and I think, for me, I was trying to think of ones that could be not platform specific, more universal."}, encapsulating the benefit of straightforward depiction. The whole human body in action was also used to specify a more specific use case of human-generated content, such as in Figure \ref{fig:human_singing_p23}, where P23 drew a human singing to represent audio made and recorded by a person. In addition to the whole human body, a simplified sketch of the head and shoulders is borrowed from default profile photo stand-ins, was utilized by multiple participants, some of which, like P17 used it as an iterative symbol. P17 added tools to denote the sub-categories she determined: camera, written, audio/video, but kept the central human symbol the same as seen in Figure \ref{fig:many_human_icons_P17}'s top left corner. 
A body part that was frequently depicted in isolation was the human hand, in its entirety, doing an action, or specific parts of the hand. P24 elaborated on the generative potential of the hand \textit{"the hand represent the labor that they put into to do something"}. P22 mentioned the centering of the hand and specifically the thumb in her icon,\textit{"My vision was to just make a thumb because I was thinking of identity and like how even like with all of the new technologies that come in and identity theft happens. Like there's so many systems that still depend on biometrics and thumb"} tying them to human identity (Figure \ref{fig:thumbprint_P22}). Hands are also familiar to participants in other contexts, making them recognizable, as P23 put it, \textit{"if we look at those main softwares ... like Facebook or other platforms. They use let's say like or dislike with human hands"}. 

While individual body parts were used in icon sketches, combinations also were put together to compound on their perceived associations. P10 commented on an icon he created (see Figure \ref{fig:brain_eye_P10}), \textit{"I drew a brain with an eyeball in the middle because those are some of our main functions: is thinking and and seeing and observing."} The individual body parts served as stand-ins for sensorial and cognitive abilities of humans as they interact with online content that the icon is meant to be labeling. The human brain is used as a visual shorthand for depicting the cognitive and creative aspects of humans, as seen in Figure \ref{fig:face_brain_p11}, created by P11, where the brain is made visible even through the face to tie together identity and intellect. However, P1 was an exception to the majority participant opinion on this, stating \textit{"[the] first symbol that I think about when I think about artificial intelligence is brain ... so it's the opposite of human generated"}.  
 
Beyond the physical body, there was also an effort to sketch aspects of human-ness that are not tied to body part. P25 commented on these efforts in the discussion portion, \textit{"I was thinking towards like more of a soul, maybe like archaic thing. But like you had a heart, which I thought was just like empathy"}. The heart shape was used to depict the metaphorical or symbolic associations with the human heart, which then could be extrapolated to indicate humanity's presence as well. P8 when designing an icon for the Human-AI-generation round, used the heart shape as the stand-in for the human presence in co-creation (see Figure \ref{fig:heart_number_P8}). 

\subsection{Turning AI Tangible: Machine Metaphors and Sparkles }

\begin{figure}
     \begin{subfigure}[h]{0.15\textwidth}
         \includegraphics[width=\textwidth]{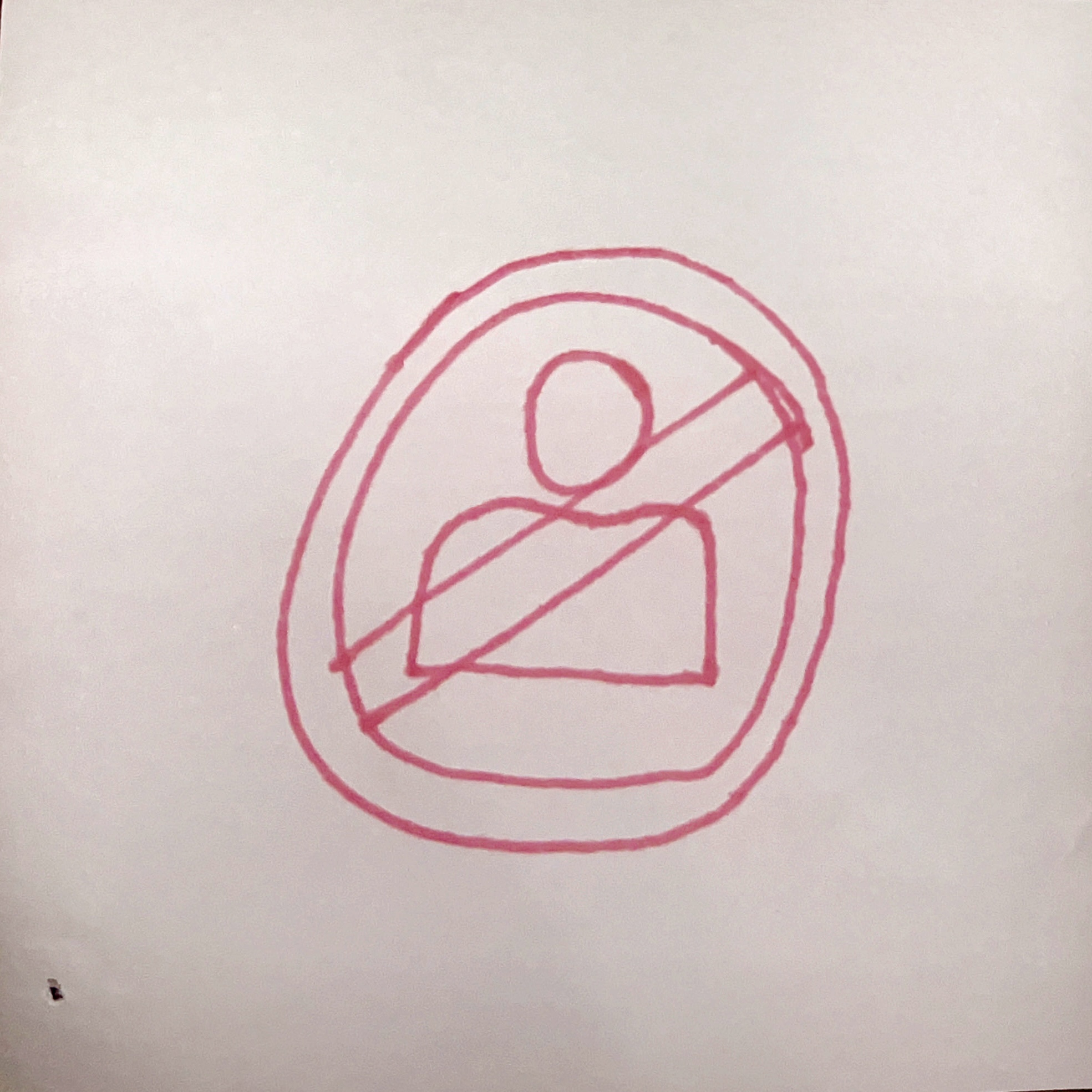}
         \caption{P15's AI-generated icon: human profile crossed out}
         \label{fig:P15}
     \end{subfigure}
     \begin{subfigure}[h]{0.15\textwidth}
         \includegraphics[width=\textwidth]{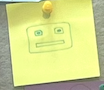}
         \caption{P24's AI-generated icon: robot face}
         \label{fig:P24}
     \end{subfigure}
     \begin{subfigure}[h]{0.15\textwidth}
         \includegraphics[width=\textwidth]{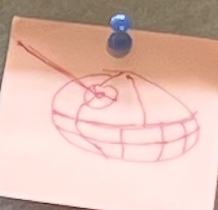}
         \caption{P28's AI-generated icon: Death Star}
         \label{fig:P28_deathstar}
     \end{subfigure}
     \begin{subfigure}[h]{0.15\textwidth}
         \includegraphics[width=\textwidth]{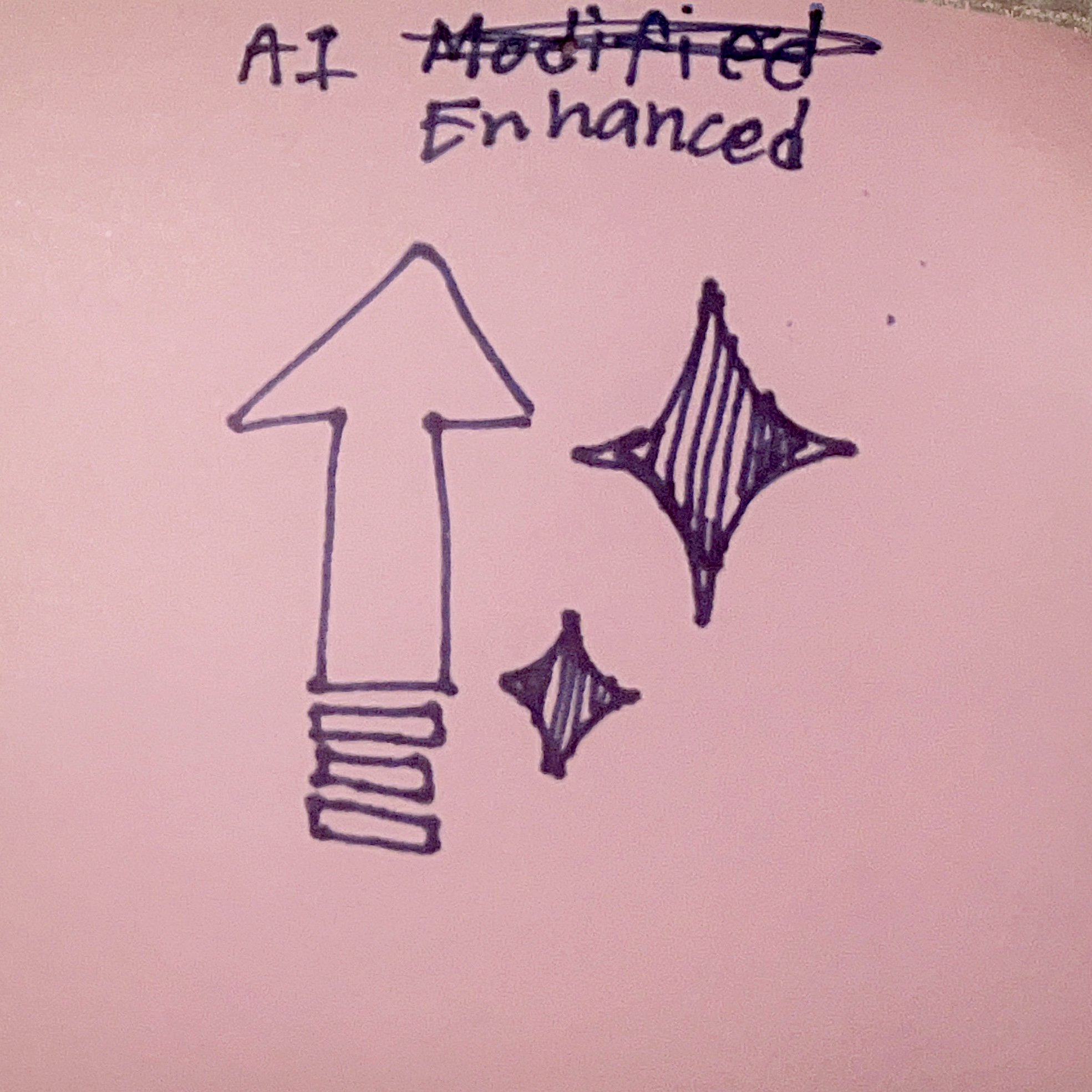}
         \caption{P20's Human-AI generated icon: upward arrow with sparkle}
         \label{fig:P20}
     \end{subfigure}
     \begin{subfigure}[h]{0.15\textwidth}
         \includegraphics[width=\textwidth]{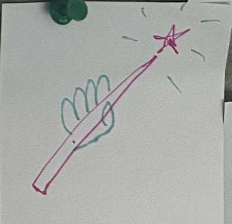}
         \caption{P12's Human-AI generated icon: hand holding sparkling wand}
         \label{fig:P12}
     \end{subfigure}
        \caption{Use of machines and sparkles for visual depictions of AI in sketched icons}
        \label{fig:ai_sparkle}
\end{figure}

Participants discussed the difficulties in drawing sketch 
for the AI-generated media as P21 summarized \textit{"It's really hard because AI isn't a tangible thing, and so we all have these. Like we're all drawing on existing depictions in order to make it like we don't have any kind of universal concept of what AI is"}. This difficulty led to three veins of sketches: leaning on adjacent depictions of machines and most commonly, the "AI Sparkle" (often in combination with other element). A thread through all the discussions was the inverse-of-human design logic, that the participants worked backwards from what was not human, to identify how to represent what made AI generation different. The most straightforward example of such logic was one of P15's AI-generated icon sketches which simply is a human symbol crossed out (Figure \ref{fig:P15}). 

The adjacent machine analog most used by participants was the equation of AI with robots (see Figure \ref{fig:P24}). As P17 put it, \textit{I think it's very simple, and everyone knows what robots look like"}. The robot is a familiar and accessible to draw, making it a an instantly recognizable icon or part of an icon indicating artificial construction. In addition to the robot, some participants had individual ideas of how to represent artificiality. Mechanical gears were used by P26. P28 used a pop culture reference to illustrate his point, \textit{"I'm thinking something that represents something very manufactured and unnatural, and like so, a lot of people did Earth as the human generation. I was like, 'What is the opposite of Earth?' I was like, 'Oh, the Death Star'"} (Figure \ref{fig:P28_deathstar}).

The "AI Sparkle", most commonly referred to as "sparkle" by participants, though some on occasion did use the terms "stars" or "lights" were used, was widely recognized as being associated with generative AI. While some participants made use of the familiarity of the symbol, other interrogated the acceptance of the symbol as representing relation to AI. Along with its AI association, the sparkle was connected by participants to magic more generally, leading to mythical or magical imagery being a stand-in for AI, one step removed. For example, P12 drew a magic wand with the sparkle at the tip and a unicorn with a human rider to represent Human-AI generation (Figure \ref{fig:P12}). P20 used the sparkle in her design for the sub-category "AI-enhanced" under the Human-AI generated round (see Figure \ref{fig:P20}). P1 had a virtually identical icon, despite them being in separate co-design workshop sessions. P20 leaned into the positive connotation of the word "enhanced" and connected it to her positive association with generated AI tools, \textit{"then enhance and think like upgrading. So like enhance upgrading. So that's why I have the arrow upgrade arrow stuff"}. P17 opposed the associated due to caution related to the technology, \textit{"I feel the stars or sparkles don't really represent like the harm that can be done by AI"}. P21 had similar sentiments, \textit{"[it has] this like positive tint to it, and I don't know that we need that kind of editorializing in our logos"}.  

\subsection{Line, Shape, Form, and Color: Associations}
\begin{figure}
     \begin{subfigure}[h]{0.2\textwidth}
         \includegraphics[width=\textwidth]{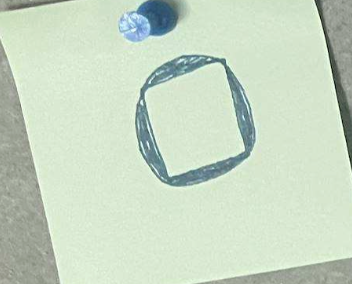}
         \caption{P10's Human-AI generated icon}
         \label{fig:P10_shapes}
     \end{subfigure}
     \begin{subfigure}[h]{0.15\textwidth}
         \includegraphics[width=\textwidth]{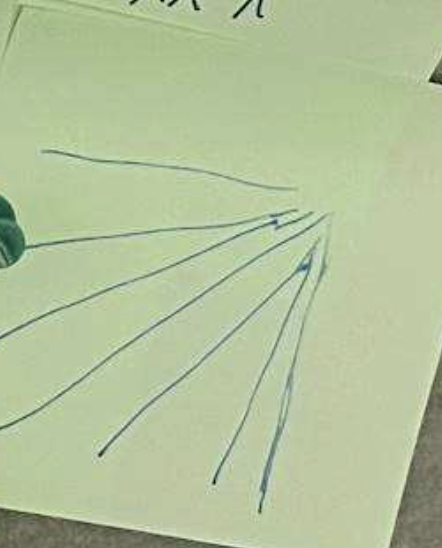}
         \caption{P10's AI-generated icon}
         \label{fig:P10_lines}
     \end{subfigure}
     \begin{subfigure}[h]{0.18\textwidth}
         \includegraphics[width=\textwidth]{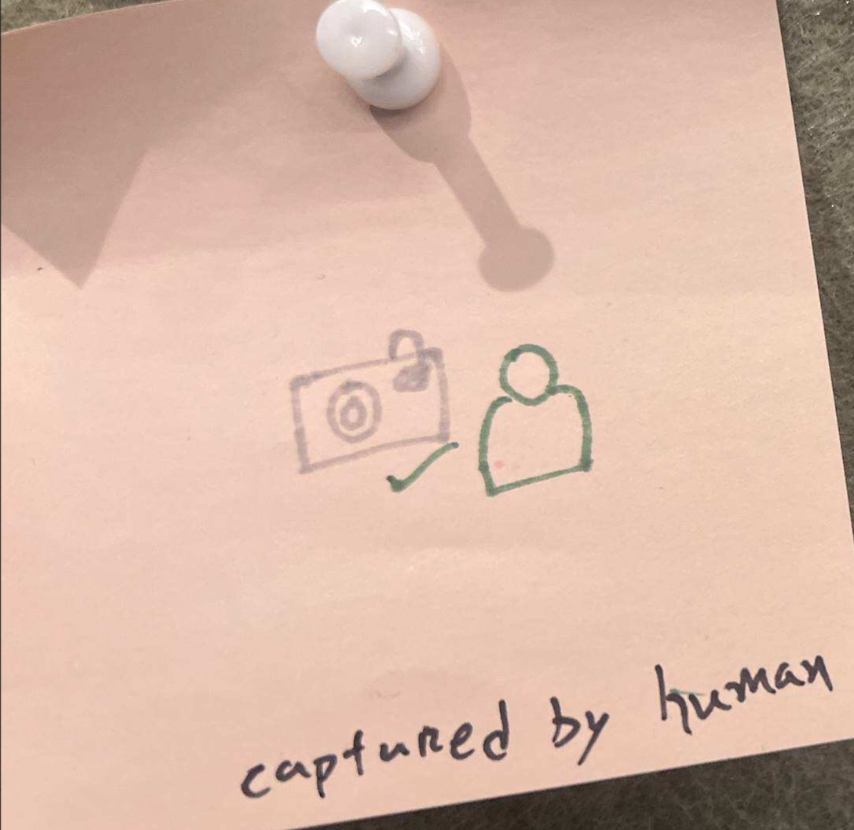}
         \caption{P6's Human generated icon}
         \label{fig:green_human_P6}
     \end{subfigure}
     \begin{subfigure}[h]{0.2\textwidth}
         \includegraphics[width=\textwidth]{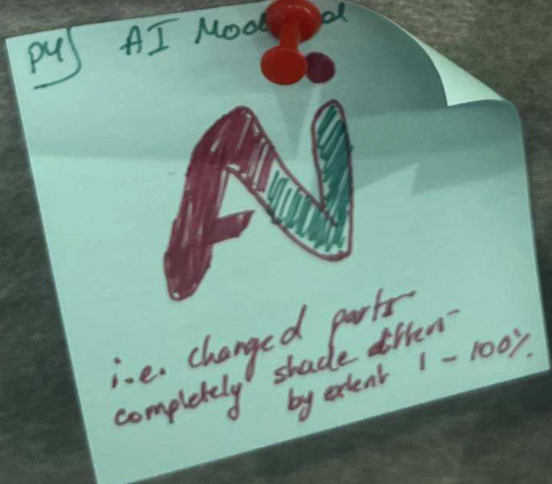}
         \caption{P4's Human-AI generated icon}
         \label{fig:contrasting_color_P4}
     \end{subfigure}
        \caption{Use of shape, line, and color in sketched icons}
        \label{fig:line_shape_form}
\end{figure}

\subsubsection{Roundness and Circles}
In three out of the four co-design workshop, the association between humanity, natural world, and "roundness" was brought up either in participant explanations of their icon sketches or in the discussion. P3 stated in a discussion comparing icons for Human-generated and AI-generated categories, \textit{"it's like people, it's more round and the head is completely circle. So for AI, kind of symbolize that it's a robot more square for design"}. The head was the most directly referred to as round or circular and was also one of the most commonly used body parts to depict human presence as a whole, tying the two elements together. In addition, circles were also used as a containing element of the icon designs, as P17 said, \textit{"it's a common symbol that icons are round, and even like traffic lights, and I feel even in our apps in our phones. So round felt like it's the it's an easily understood shape"}. Therefore, there is a distinction between circles used within the core of the icon and a circular border drawn around the intended icon, with one ascribing symbolic relevance to the roundness, the latter using to signal its status as an icon. 
\subsubsection{Straight Lines and Squares}
P24 explains her association with rectangles and artificiality, describing them as the opposite of nature, \textit{"For example, our Earth is not rectangle or other sun. I mean, in the universe, we really don't have rectangle shape, even in animals"}. The idea that rectangular shapes and then extrapolated from that, straight lines, are artificial, was present in multiple icons, especially for the AI-generated category. P10 stated when explaining his design rationale for his icon (Figure \ref{fig:P10_lines}), \textit{"I drew lines converging to one point, and then I also did a point that diverges, and then I also drew lines that then the next line is it goes one line ... and that's going to symbolize when you put in a prompt. The AI will then use like synoptical research and then converge it to an image"}. The culmination of the idea that circles = natural = human and rectangles = artificial = AI can be seen by another icon in Figure \ref{fig:P10_shapes}, where these symbols were taken to their simplest form to represent Human-AI collaboration. 
\subsubsection{Colors}
Colors are utilized in icon creation in combination with other symbolic cues and were only directly mentioned as being an intentional part of the design for P4, P6, and P17. Use of color fell into two categories, symbolic meanings associated by the participants, and use of color to emphasize contrasting elements in the icon. 

For use of symbolic meaning of colors, past or common associations were reached for, such as in P6 stating, \textit{"because green in general, when we see green, we think of like good or verified stuff like that. So by seeing a green human here ... It was a human that has done that"} (Figure \ref{fig:green_human_P6}). P6 used the colors associated with traffic lights, red (stop) and green (go), to denote AI-generated and Human-generated respectively. P4 had to say, \textit{"Red or green for human...Like blood is red, green nature is red. Like fall leaves color"}, indicating while there was some agreement over the color green, there is not an exact match of color to concept. Nuances of Human-AI generated were given color symbolism pulled from multiple sources, AI-modified was drawn in blue, as P6 said,\textit{"when I try to modify a doc, when you select everything, it's in blue"}. The colors selected as shown before, were not unanimously associated to the same categories by participants. P6 utilized the color gold for AI-enhanced, as subcategory of Human-AI generation, stating, \textit{"Because with golden, I associate enhancing stuff"}. P17 also utilized gold, but for a human figure, as she stated, \textit{"the skin color is like representing the golden is representing human skin, and if you see WhatsApp, then it has like this in golden and then different colors. So golden is like universal, like not picking up a specific shade"}. P17 borrowed from existing emoticon color choices, such as making human skin bright yellow or as stated "gold", to not exclude or privilege a realistic skin tone when attempting to represent all of humanity. P4 then connected AI with \textit{"something like electric blue, like neon colors, like something that you feel is synthetic"}. The natural synthetic visual language divide extended to colors as well as shapes. While in figure \ref{fig:contrasting_color_P4}, P4 used the contrasting colors, \textit{"Not the like red and green, but like in general, like two colors"} to emphasize and create contrast for the quantification aspect of her design for a Human-AI generated icon. 


\subsection{Cultural and Linguistic Considerations }

\begin{figure}
     \begin{subfigure}[h]{0.18\textwidth}
         \includegraphics[width=\textwidth]{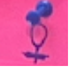}
         \caption{P25's Human generated icon}
         \label{fig:ankh_P25}
     \end{subfigure}
     \begin{subfigure}[h]{0.14\textwidth}
         \includegraphics[width=\textwidth]{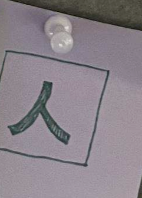}
         \caption{P7's Human generated icon}
         \label{fig:chinese_char_P7}
     \end{subfigure}
     \begin{subfigure}[h]{0.18\textwidth}
         \includegraphics[width=\textwidth]{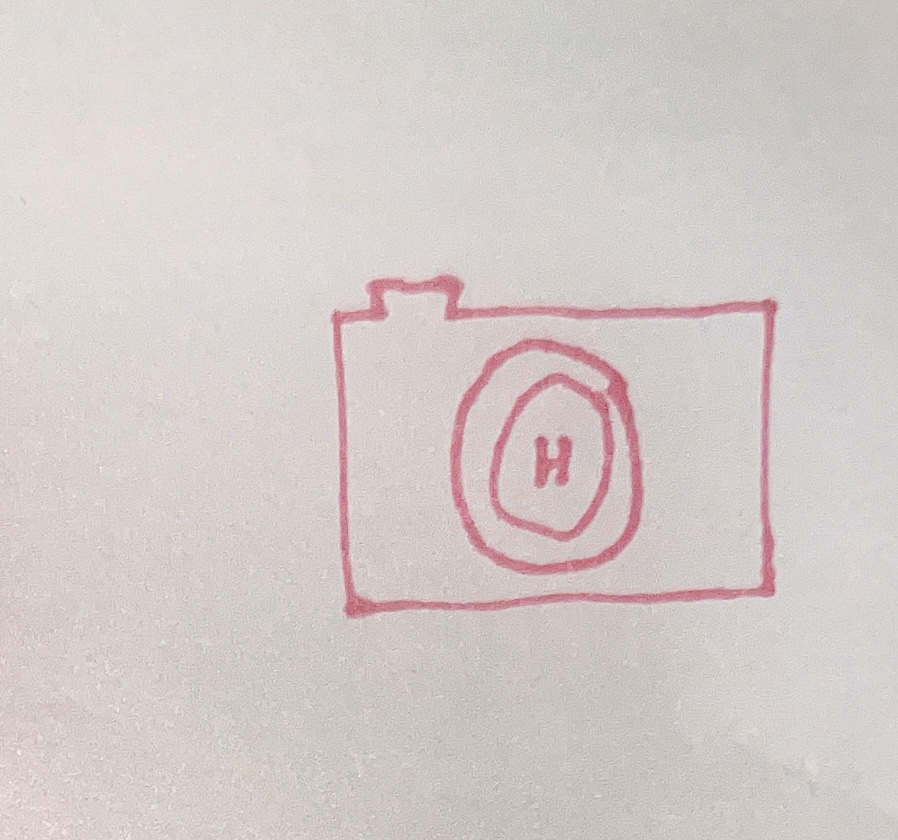}
         \caption{P15's Human generated icon: camera capture with the letter 'H'}
         \label{fig:p15_letter_h}
     \end{subfigure}
     \begin{subfigure}[h]{0.18\textwidth}
         \includegraphics[width=\textwidth]{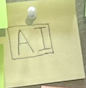}
         \caption{P29's AI-generated icon: text-based}
         \label{fig:p29_text_ai}
     \end{subfigure}
        \caption{The sketched icons that used language or culturally centered symbols}
        \label{fig:cultural}
\end{figure}

The symbols used within the icons were informed by the participant's lived experience and culturally informed visual vocabulary. P25 explained of his Human-generated icon sketch, \textit{"This one is like inspired by the ancient Egypt symbol of life, the Ankh symbol. But I thought it also looked like a universal sign of a human"} (see Figure \ref{fig:ankh_P25}). The ankh symbol represents the "breath of life", though this meaning translating as an assumption of universality requires knowledge of Egyptian culture. There are limits to the overlap in visual recognition between groups of different cultural backgrounds, breaking down the concept of true universality in visual symbols. 

In addition to the shared visual symbolic language within cultural groups, the language of the participants contributed to the thought process behind icon sketches. P11 commented on P7's icon, elaborating on the input of their shared cultural background in her sketch, "Because this is actually also a Chinese character meaning human, so I feel like that probably be more straightforward for people with Chinese linguistic background" (see Figure \ref{fig:chinese_char_P7}). Use of textual elements always leans on an assumption of a shared language. This was also seen by those participants that leaned on the English language, the language of the workshop. P15 explained, \textit{"as trying to keep it simple, which was a challenge, so I eventually switched to the idea of including an H in the center of whatever I was trying to draw, whether or not it turned out well"} (see Figure \ref{fig:p15_letter_h}). The "H" was elaborated to stand for "human". 

The assumption that letters or text being included is a simplifying factor is based on an implicit assumption of shared language that may or may not be true. Though, participant's were also cognizant of the limits of using text or letters. On the trend of including the abbreviation "AI" within the icons or as the totality of the icon, see Figure \ref{fig:p29_text_ai}, P8 stated, \textit{"Just keep in mind that in another language, maybe I would like to have something more general for all languages, not only for English speakers. So maybe AI in another language is not artificial intelligence. So maybe [it] means something different"}.
\subsection{Labor and Tools as Metaphors for Creation}
\begin{figure}
     \begin{subfigure}[h]{0.18\textwidth}
         \includegraphics[width=\textwidth]{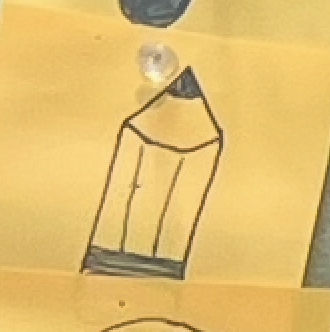}
         \caption{P21's Human-generated icon: pencil}
         \label{fig:P21}
     \end{subfigure}
     \begin{subfigure}[h]{0.18\textwidth}
        {\includegraphics[width=\textwidth]{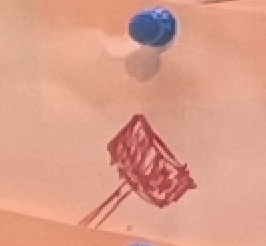}}
         \caption{P28's Human-generated icon: hammer}
         \label{fig:P28_hammer}
     \end{subfigure}
     \begin{subfigure}[h]{0.18\textwidth}
         \rotatebox{-90}{\includegraphics[width=\textwidth]{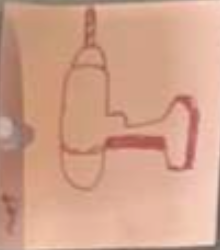}}
         \caption{P28's Human-AI icon: drill}
         \label{fig:P28_drill}
     \end{subfigure}
     \begin{subfigure}[h]{0.18\textwidth}
         \includegraphics[width=\textwidth]{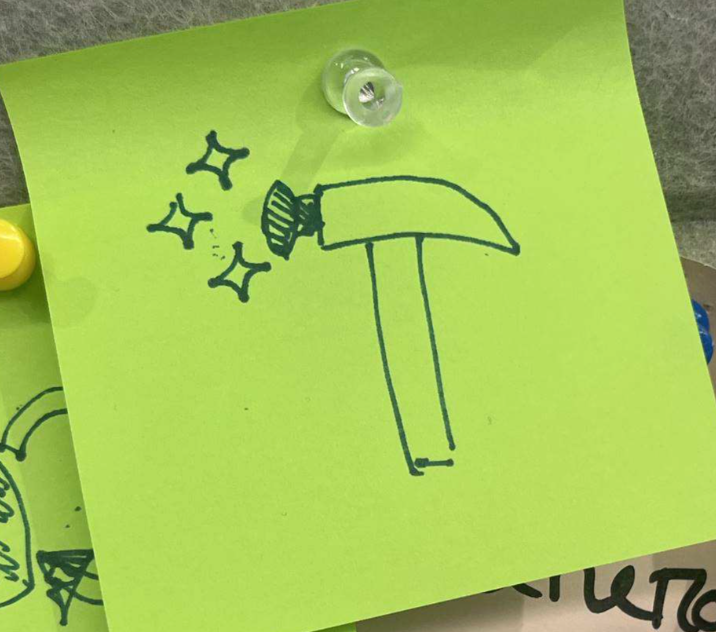}
         \caption{P1's Human-AI icon: hammer with sparkles}
         \label{fig:P1}
     \end{subfigure}
        \caption{Tools as symbols of labor and contribution in icon sketches}
        \label{fig:hammer_v_drill}
\end{figure}

In the representations of the origin of creation, the use of physical tools as visual metaphors was common among participants. P29 observed \textit{"many different tools: pencils there, cameras there, and also human hands there. Hand is also a tool, I think. So I think yeah, tool and platforms are dedicated to I think a specific function. So maybe we can use a specific icon for a specific platform"}. P21 sketched a pencil as a human-generated icon, centering the hand-held tool as a connection to humanity in its use (Figure \ref{fig:P21}).

What is considered to be a tool is not bound to something external to personhood, such as the hand. The ability of tools to overlap all three high-level categories as metaphor was also observed, with tool visuals present in Human-generated, Human-AI-generated, and AI-generated categories. What differentiated which tools were drawn to represent which category was subjective to the participant's experience. Though, there was an observable connection to perception of effort and labor in the use of a tool and how closely it was tied in the mind's of participant's to human creation. P28 drew a series of tools, beginning with \textit{"a hammer, and it's to show that real labor was put into it, so it's human generated"} (Figure \ref{fig:P28_hammer}). For the Human-AI-generated category, P28 remarked, \textit{"I just upgraded the hammer to a drill"} demonstrating an increasingly automated tool that still required human contribution to have it function (Figure \ref{fig:P28_drill}). P1 used the same metaphor of a hammer as a representation of human input in creation, however, instead of mechanizing the tool in the metaphor, P1 added sparkles (Figure \ref{fig:P1}. This magical or shiny element indicates a distance or ambiguity from the contribution of the AI tools, it is not as directly related to any physical acts of creation but rather is abstracted. 

\subsection{Caution, Risk, Verification Status \& Borrowed Icon}
\begin{figure}
     \begin{subfigure}[h]{0.2\textwidth}
         \includegraphics[width=\textwidth]{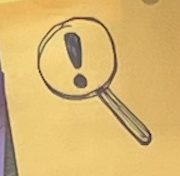}
         \caption{P21's AI-generated icon: magnifying glass with exclamation mark}
         \label{fig:P21_magnifying}
     \end{subfigure}
     \begin{subfigure}[h]{0.2\textwidth}
        {\includegraphics[width=\textwidth]{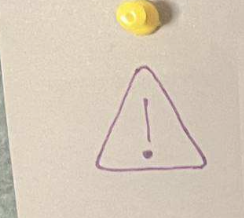}}
         \caption{\revise{P13}'s Human-AI-generated icon: caution symbol}
         \label{fig:P13_caution}
     \end{subfigure}
        \caption{Borrowed symbols for displaying caution, risk, and verified status}
        \label{fig:caution_risk_verification}
\end{figure}

Within the process of sketching, there was a pattern of caution in regard to task of drawing icons for AI labeling. This was overtly manifested in the use of symbols participants associated with warnings, danger, or caution. P13's icon for - utilized the caution sign, seen in Figure \ref{fig:P13_caution}, \textit{"I work in a lab and we see a lot of these and whenever we see this, we know to step back and think again about what we're dealing with. So it it's definitely like caution or like oh analyze again"}.

\begin{figure*}[htbp]
    \centering
    \begin{minipage}[t]{0.48\linewidth}
        \centering
        \includegraphics[width=\linewidth]{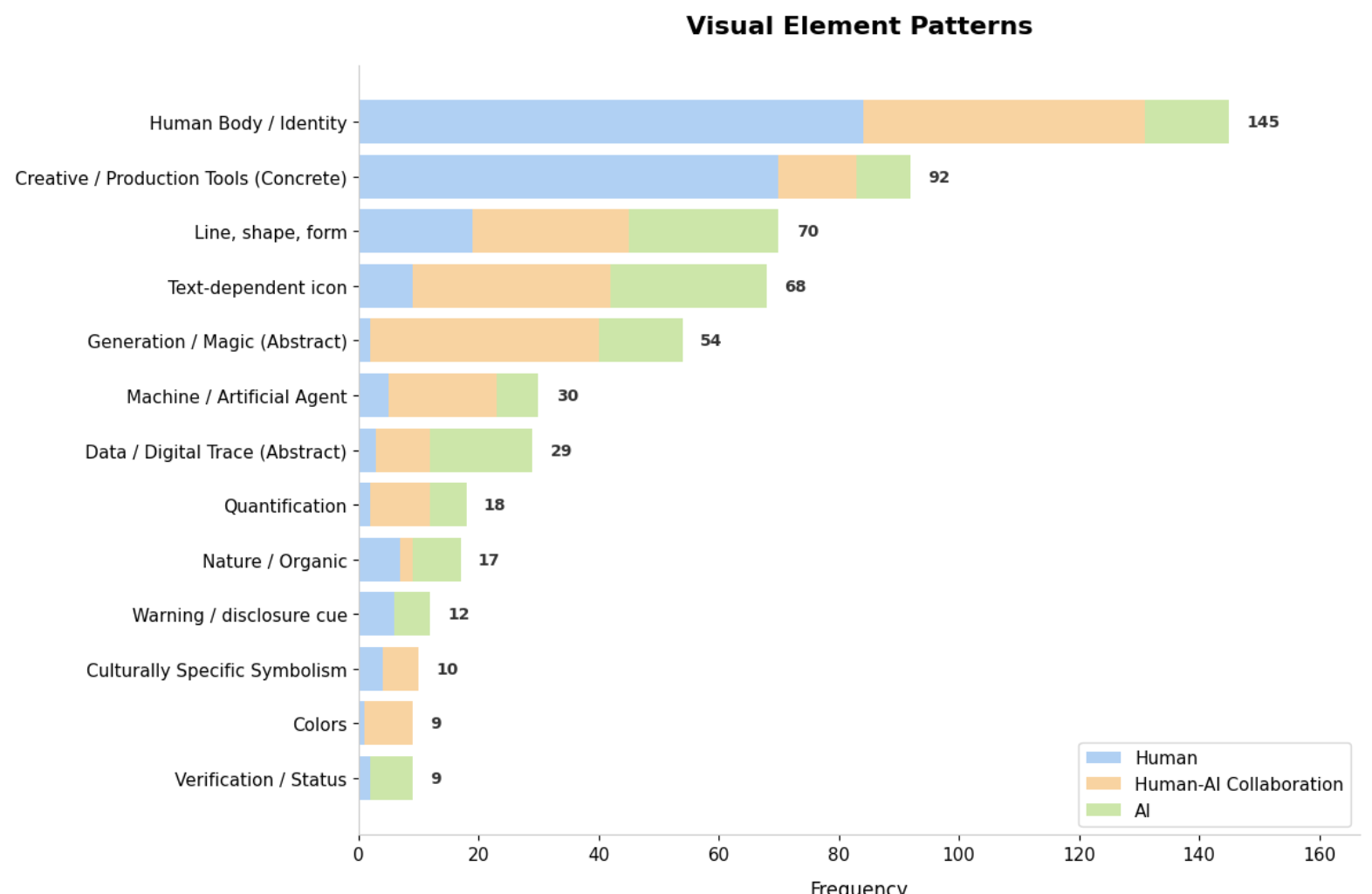}
        \caption{\revise{Frequency of each high-level visual vocabulary category found in the 420 total
        icons sketched, with the proportion of which session of each workshop they originated in (Human, Human-AI, or AI). There can be be more than one visual element present in each icon sketched. 
        }
        }
        \label{fig:stacked-bar-sketches}
    \end{minipage}
    \hfill
    \begin{minipage}[t]{0.48\linewidth}
        \centering
        \includegraphics[width=\linewidth]{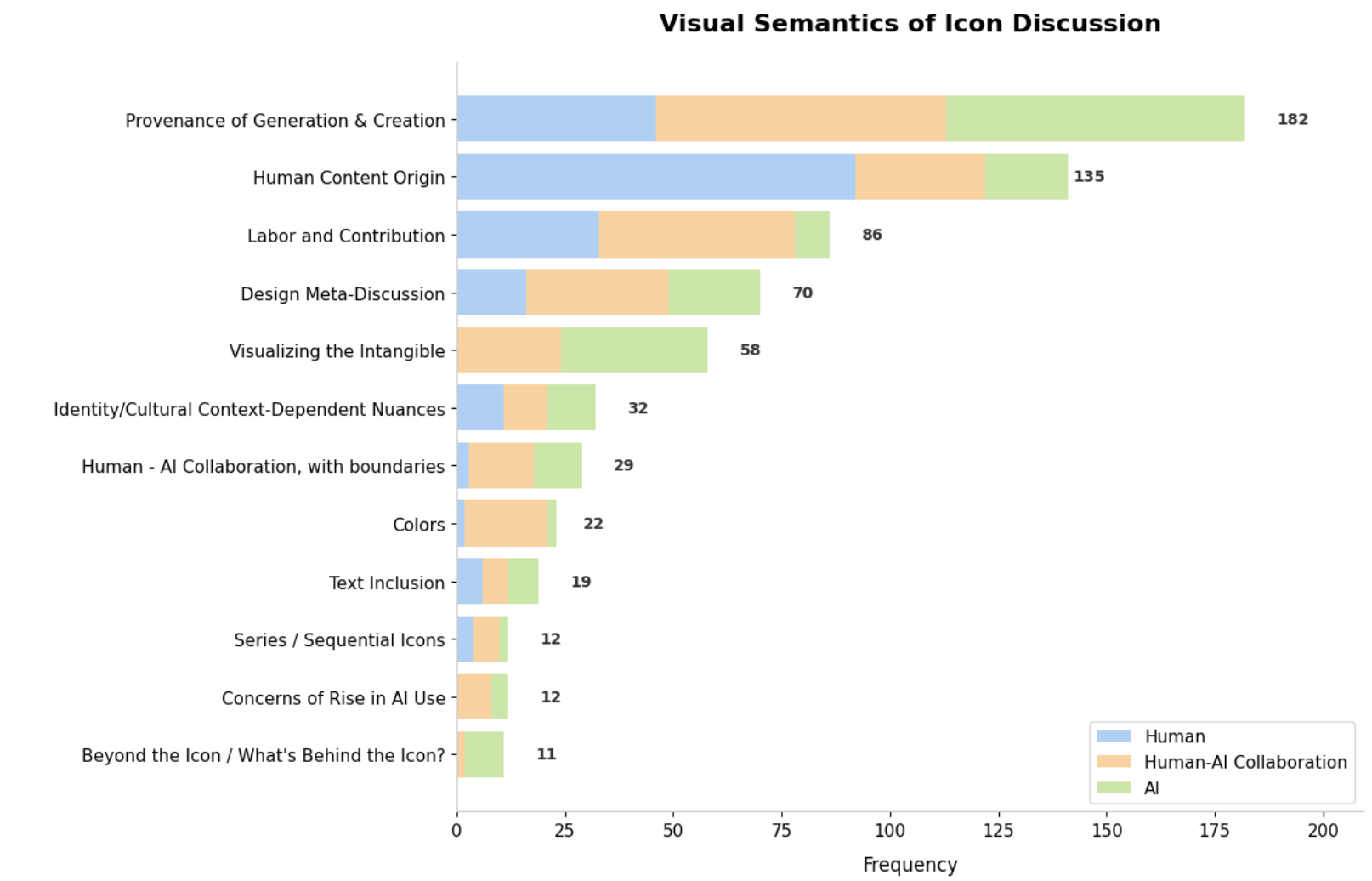}
        \caption{\revise{Frequency of the semantic content of each discussion session across Human, Human-AI, or AI totaling in 671 semantic discussion points. Participants can make multiple points in the discussion about different semantic elements of the same icons, or about a group of icons in general. 
        } 
        }
        \label{fig:stacked-bar-discussion}
    \end{minipage}
\end{figure*}



\begin{table*}[t]
\centering
\caption{Frequency of visual codes and textual transcript
codes from group discussions. Frequencies are presented as
totals of high-level codes. Full granular code frequencies
are provided in Appendix A.}
\label{tab:combined_visual_codes}

\scriptsize
\setlength{\tabcolsep}{3pt}
\renewcommand{\arraystretch}{1.12}

\begin{tabular*}{\textwidth}{@{\extracolsep{\fill}}
p{0.21\textwidth}rrrr
@{\hspace{10pt}}
p{0.21\textwidth}rrrr
@{}}

\toprule

\multicolumn{5}{c}{\textbf{Visual Element Patterns}} &
\multicolumn{5}{c}{\textbf{Visual Semantic Vocabulary}} \\

\cmidrule(r){1-5}
\cmidrule(l){6-10}

& Total & Human & \shortstack{Human-\\AI} & AI
& & Total & Human & \shortstack{Human-\\AI} & AI \\

\midrule

Human Body / Identity & 145 & 84 & 47 & 14
& Labor and Contribution & 86 & 33 & 45 & 8 \\

Data / Digital Trace (Abstract) & 29 & 3 & 9 & 17
& Human Content Origin & 135 & 92 & 30 & 19 \\

Machine / Artificial Agent & 30 & 5 & 18 & 7
& Human-AI Collaboration, with boundaries & 29 & 3 & 15 & 11 \\

Generation / Magic (Abstract) & 54 & 2 & 38 & 14
& Provenance of Generation \& Creation & 182 & 46 & 67 & 69 \\

Creative / Production Tools (Concrete) & 92 & 70 & 13 & 9
& Beyond the Icon / What's Behind the Icon? & 11 & 0 & 2 & 9 \\

Verification / Status & 9 & 2 & 0 & 7
& Identity/Cultural Context-Dependent Nuances & 32 & 11 & 10 & 11 \\

Warning / disclosure cue & 12 & 6 & 0 & 6
& Text Inclusion & 19 & 6 & 6 & 7 \\

Text-dependent icon & 68 & 9 & 33 & 26
& Visualizing the Intangible & 58 & 0 & 24 & 34 \\

Nature / Organic & 17 & 7 & 2 & 8
& Design Meta-Discussion & 70 & 16 & 33 & 21 \\

Colors & 9 & 1 & 8 & 0
& Colors & 22 & 2 & 19 & 2 \\

Line, shape, form & 70 & 19 & 26 & 25
& Series / Sequential Icons & 12 & 4 & 6 & 2 \\

Culturally Specific Symbolism & 10 & 4 & 6 & 0
& Concerns of Rise in AI Use & 12 & 0 & 8 & 4 \\

Quantification & 18 & 2 & 10 & 6
& \textbf{Total} & \textbf{668} & & & \\

\bottomrule
\end{tabular*}
\end{table*}
Less overtly, a desire to express intent was related to participant  concerns over AI. P23 called out what she perceived to be a lack of focus on the \textit{"threat of AI. We all think that it can be helpful, can merge, and it can be beside human. But ... for example AI can be used for kind of war and those kind of thing, or AI can overcome us and you know, can overpower us"}. These comments were made in the AI-generated category discussion, indicating anxieties about ceding too much away from humans, which can inform the design choices for the icon labels. P5 addressed these concerns through attempting to capture the nebulous "intent" variable. \textit{"For example, yeah, some AI generated contents are created for good purpose. Some are created for malicious purpose, and people actually need to know the intent ... I would say that according to my perspective, the intent would play a much bigger role rather than the niche area of how the content was generated."} Yet, this desire to shift the focus to intent was not reflected in the icons sketched by P5. Nor could the method of capturing intent be clearly elaborated on, outside of vaguely stating a desire to expand platform content moderation to define "good" and "bad" intent. The inclusion of intent as a definable, objectively definable variable, for moderation to define rather than something teased out in their icon sketches reflects the difficulty of participants to visualize how to classify and address potential AI harms while also making icons that are simple but effective at communicating such nuances. 

\begin{table*}[ht]
\centering
\caption{
\revise{Visual convergence \& semantic contestation} quadrants for candidate AI icons.}
\label{tab:perceptual-quadrants}
\begin{tabular}{P{2.2cm} P{5.6cm} P{5.6cm}}
\toprule
 & \textbf{Low semantic contestation} & \textbf{High semantic contestation} \\
\midrule
\textbf{High visual convergence} &
\cellcolor{cellgreen}\textbf{Shared visual vocabulary} $\rightarrow$ strongest standardization candidates &
\cellcolor{cellamber}\textbf{Familiar but ambiguous} $\rightarrow$ e.g., \textit{sparkle}: recognizable as \revise{human or} AI-related, but unclear whether generation, enhancement, 
or quality \\
\addlinespace
\textbf{Low visual convergence} &
\cellcolor{cellblue}\textbf{Potential emerging convention} $\rightarrow$ meaning may be clear but visual form has not stabilized &
\cellcolor{cellred}\textbf{Fragmented vocabulary} $\rightarrow$ poor candidate for standalone L1 disclosure \\
\bottomrule
\end{tabular}
\end{table*}
\section{RQ3: \revise{Patterns of Visual Convergence and Semantic Contestation} 
} 
\subsection{\revise{Distribution of Visual Vocabulary}}
\revise
{\noindent\textbf{Visual Element Patterns.}} Across four co-design workshops,
the sketch corpus comprised 168 icons for human-generated content, 132 for human–AI-generated content, and 120 for AI-generated content.
Participants described AI-generated content as comparatively abstract and difficult to imagine, noting fewer familiar real-world phenomena from which to draw visual associations. This difficulty in grounding AI generation in recognizable concepts may help explain the progressively lower number of icons produced for Human–AI and AI-generated content compared with Human-generated content.
The visual element pattern that was most commonly represented, with instances in all three categories, was those related to the human body/identity (Figure \ref{fig:stacked-bar-sketches}). Within that category of 145, as can be assumed it was most utilized in the sketches for the human-generated category which made up 84, though human elements still were present even in the AI category with 14 total elements.
With the color pattern being least (9) with 8 in Human-AI collaboration, and one in the Human category. 
Within the Human-AI collaboration sketching round color served a purpose, while it had associated meaning across both rounds, for the collaboration it highlighted contrast between the contributing efforts of the human and the AI, an example in Figure \ref{fig:contrasting_color_P4}. The culturally specific symbolism also had a lack of icons in the AI round, with 2 in the Human category and 5 in the Human-AI category, Figure \ref{fig:stacked-bar-sketches}.

\begin{table*}[t]
\caption{\revise{Main symbol families synthesized as future candidate icons design. Evaluated from coded discussion, the number of times it was verbally discussed, and visual instances, number of elements found within the sketched icons
. Workshops = number of the four sessions, ambiguity and interpretive placement based on the definition
} 
} 
\label{tab:symbol-families}
\footnotesize
\setlength{\tabcolsep}{2.5pt}
\renewcommand{\arraystretch}{0.95}
\setlength{\abovecaptionskip}{3pt}
\setlength{\belowcaptionskip}{0pt}
\begin{tabular}{@{}L{0.13\linewidth}L{0.27\linewidth}L{0.09\linewidth}L{0.24\linewidth}L{0.19\linewidth}@{}}
\toprule
\textbf{\revise{Symbol family}} & \textbf{\revise{Related discussion codes (instances)}} & \textbf{\revise{Workshops (of 4)}} & \textbf{\revise{Main sources of ambiguity}} & \textbf{\revise{Interpretive placement}} \\
\midrule
\revise{Sparkle (42)} & \revise{Sparkle as enhancement (10); sparkle deliberately avoided (5); gendered (2); younger users (2)} & \revise{4} & \revise{AI vs.\ enhancement vs.\ magic; gender and age coding; positive tone} & \revise{High convergence, high contestation} \\
\revise{Human body (42)}, \revise{face (58)}, \revise{hands (21)}, \revise{heart (6)} & \revise{Body as primary marker (47); hand as extension of labor (18); face/mouth (11); heart (8); hand as personhood (7)} & \revise{4} & \revise{Human-related, \ human-authored; identity, \ authorship} & \revise{High convergence,} 
\revise{Low contestation} \\
\revise{Robot / machine (6), data forms (22)} & \revise{AI as machine equipment (37); intangible technology iconography (20); inverse-of-human logic (27)} & \revise{4} & \revise{Does not distinguish autonomous from assisted AI} & \revise{High convergence; Low contestation }  \\
\revise{Human--machine combinations (10)} & \revise{Transhumanist symbolism (15); handshake (4)} & \revise{4} & \revise{Combine two convergent elements; evaluation needed} & \revise{High convergence, Low
contestation, Promising when combined}  \\
\revise{Quantification (14), Split colors as proportion (2)} & \revise{Tool-as-labor (20); effort-level object and extent of involvement (6)}
& \revise{4} & \revise{Same tool combining with AI/human instance clarifies the categories} & \revise{Low convergence, low contestation} \\
\revise{Magic objects (wand etc.) (54)} & \revise{Magic/occult association with technology (12)} & \revise{3} & \revise{One step removed from the sparkle; concentrated in one workshop} & \revise{Low convergence, high contestation} \\
\revise{Text (68) and culturally specific symbols (3)} & \revise{Text over symbol (14); Chinese characters (7); letter H (3); ``AI'' not generalizable (2); ankh (1)} & \revise{2 (Chinese and Egyptian char.)} & \revise{Depends on shared language or culture} & \revise{Low convergence, high contestation} \\
\revise{Color} & \revise{Color associations (18); contrasting colors (6)} & \revise{3} & \revise{Assignments differ across participants} & \revise{Low convergence, high contestation} \\
\revise{Provenance visual (Layering / Before-after)(12)} & \revise{Entry-Point Attribution (9); Sourcing for Visible Creation/Edit History (6)} & \revise{4} & \revise{Point of entry/origin vs. chain of changes/process} & \revise{Higher convergence, low contestation} \\
\revise{Line, Shape, Form (70)} & \revise{Organic Curves vs. Geometric Lines (34)} & \revise{4} & \revise{Associations too abstract, lack of concreteness} & \revise{High convergence, low contestation} \\
\bottomrule
\end{tabular}
\end{table*}
\begin{figure*}[h]
     \centering
     \includegraphics[width=0.8\linewidth]{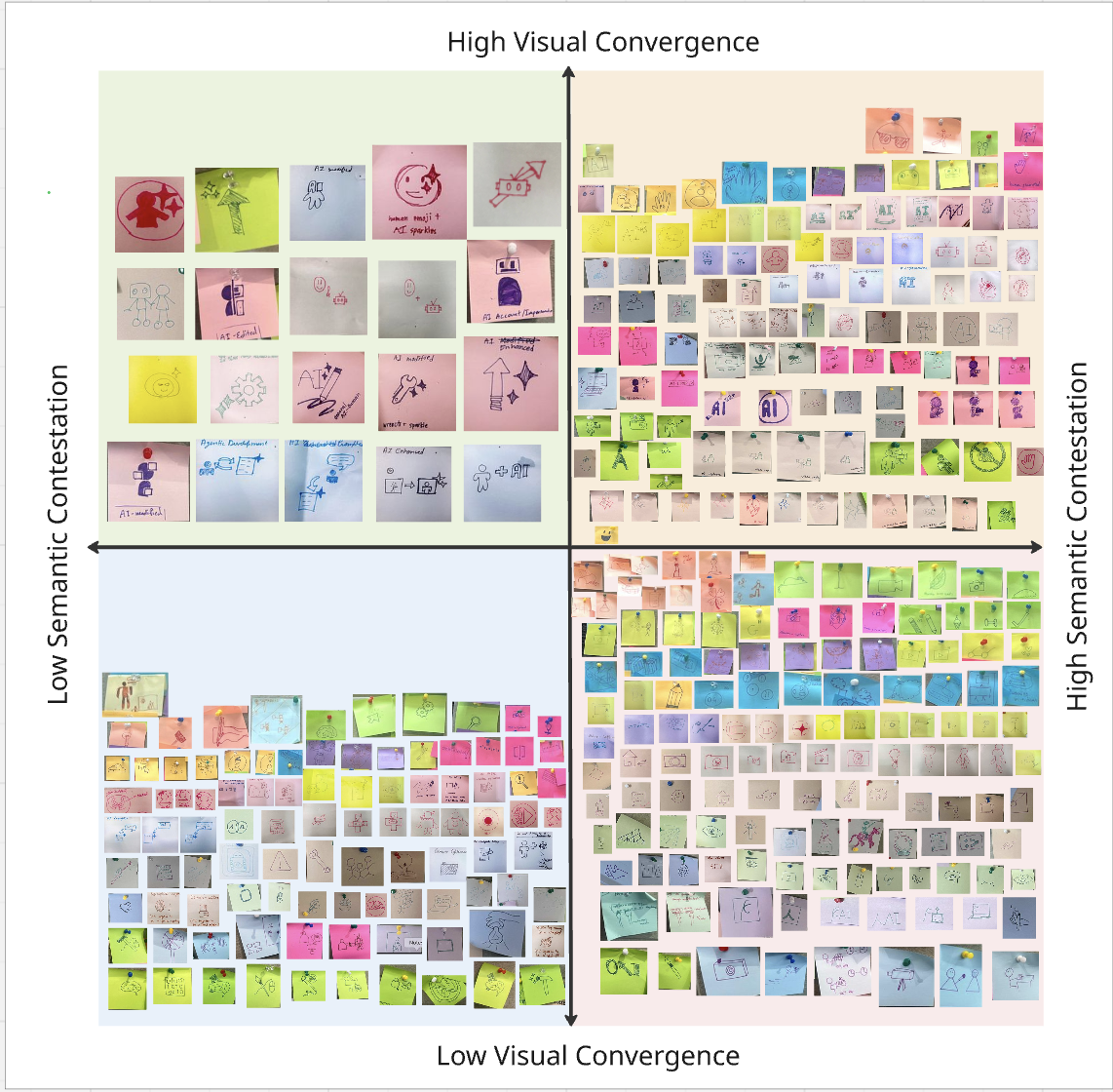}
     \caption{\revise{All icons plotted across the quadrants of semantic contestation and visual convergence, following the same placement and color scheme as the definitions in Table \ref{tab:perceptual-quadrants}.}}
     \label{fig:visual codes}
 \end{figure*}

\revise{\noindent\textbf{Visual Semantics Patterns.} Within the semantic of the icon sketches, 668 codes were captured total across four workshop sessions
with highest frequency category to be Provenance of Generation with 182 instances, followed by Human Content Origin at 135
. This highlights the discussion around origin of content was human-centric, with the specific visual vocabulary of 'human as the default assumption' of content origin
Table \ref{tab:combined_visual_codes}.
When straying from the human-centric-ness to visualize the intangible technology that is AI, the high level category had 58 instances, Table \ref{tab:combined_visual_codes}. Accompanying that is 70 instances of Design Meta-Discussion, demonstrating the careful thought of the participants behind each icon, even if some were ideations of the moment. Simplicity and an attempt for universality were the codes of that category with instance of 30 and 15 
. The least numerous category was Beyond the Icon / What's Behind the Icon?, which was broken down to Sourcing for Visible Creation/Edit History (6) and capturing intent (5).
Intent is less represented than codes that deal with the output of creation, be it human or AI. This category also was not mentioned in the human discussion sessions, showing that provenance and intent tracing are associated more with some level of AI contribution, while not regarded in sole human contribution, see Figure \ref{fig:stacked-bar-discussion}. }


\subsection{\revise{Mapping Candidate Symbols Across the Two Dimensions (Visual Convergence \& Semantic Contestation)}
} 
We treat a visual form as convergent when it was produced by several participants, recurred in more than one workshop session, or was named by participants as familiar. Whereas, we treat a form as semantically contested when discussion segments or sketch explanations attributed different or opposing meanings to it, questioned whether it should be used, or flagged its dependence on a particular language, culture, or age group. 

Across participants, visual elements varied not simply in whether they were recognizable, but in the degree to which their meanings converged. Some symbols showed some convergence, including human silhouettes, hands, and bodily features represented human presence or labor, while robots and machine-like forms frequently represented artificial or computational production  across the workshop round. \revise{
Participants used pencils, cameras, hands, and other tools to represent acts of creation with the meaning shaped by how the tool was depicted and the contribution attributed to it. These recurring associations provide evidence of a shared visual repertoire.}

However, visual convergence may not necessarily simply semantic convergence. 
For instance,  sparkle provides a case where participants repeatedly produced and recognized sparkles in relation to AI which dictates \revise{high} convergence at the level of visual element, yet most participants contested and associated it with AI enhancement, magic, improvement, gendered aesthetics, and younger users' technological conventions. Some questioned its neutrality and cross-generational intelligibility. P16 expanded that it is, \textit{"maybe also [an] age thing. Like it might be popular in younger generation than as the older"} while P16 and P21 perceived it as gendering of the sparkle symbol, \textit{"these [sparkles] are not neutral. It's more like a girly thing"} P18 echoed this sentiment, \textit{"If it's like a senior, ... [that] doesn't really have the knowledge, they would be kind of mixed up about what the sparkle means"} 

We applied the framing of Table~\ref{tab:perceptual-quadrants} to the main symbol families.
\revise{We also found magnitude of labor and a proportion-based (graded) design where participants expected for icon itself to encode} how much of the content originated with AI.
\revise{We categorize this as low-convergence, low-contestation quadrant (Table~\ref{tab:symbol-families}) because visual convergence such as, percentages (10), stopwatches (2), time banking (1), Venn diagram (1), and contrasting colors with filled letter (2) were each used by one or a few participants. Semantic contestation was also low, because participants did not dispute what these forms meant. A percentage, a timer, or an overlap was read as ``how much,'' and each explanation was intelligible to the group.}

\section{Discussion} 
Our finding indicated the central implication that provenance disclosure is not only a problem of making AI involvement visible rather deciding what aspect of a production history should be made visually salient and whether viewers will assign the intended meaning to that representation. 
Our findings show why this distinction matters 
\revise{from the very first layer of interaction which is often visual~\cite{gdprInfo, C2PAUserExperience}}. In this section, we discussed those boundaries and design requirements. 

\subsection{Boundaries of Human-Generated, Human–AI, and AI-Generated Content for Platform Disclosure}

Understanding the way people craft the boundaries of definitions of Human-Generated, Human–AI, and AI-Generated Content in their minds is necessary to inform how such information needs to be disclosed on platforms that hosts a variety of content origin artifacts. While content labels have communicated wether or not there is AI involvement in digital content, there are still gaps in communication, as it not a neutral, and may not have the same associated connotation to all who view it \cite{altay2024people}. Our participants expressed an understanding of human creation as the default when viewing online content and deviations from that expectation lead to confusion and ambiguity, not sufficiently addressed by the textual term "AI-generated" \cite{burrus2024unmasking, noor2027designing}. Cases with both human and AI contribution lead to the greatest variance in agreement over the boundaries of the terms, with some participants rejecting the need for specification and quantification in relation to categorization, finding it redundant, while others found sub-category terms such as "AI-enhancement" to have meaningful and nuanced implications that needed to be represented \cite{C2PAUserExperience}.

The perceptual thresholds identified in this work (Table \ref{tab:perceptual-quadrants}) can help address the complexities of content disclosure when designing for provenance icons. \revise{Visual convergence covers how recognizable the visual form of an icon or icon element is; in essence, has it stabilized? Semantic contestation is in relation to the meaning being conveyed; is there understanding of the content origin? }Those icons with high visual convergence and low semantic contestation demonstrate a shared visual vocabulary, indicating that those of this category are the strongest standardization candidates. On the other end of the two spectrum's, those with high semantic contestation and low visual convergence are more likely to run into the problem of lacking "tangible" or "universal concept" due to its fragmented vocabulary. 
We therefore argue that platforms should treat category selection as an explicit interface-design decision rather than a backend classification detail. 
Before choosing an icon, a system should specify the proposition the icon is intended to communicate, for instance, \revise{this paper informs the design of an entry-point indicator communicating “provenance information is available,” grounded in end users' expressed needs.}

\subsection{Design Requirements \& Standardizing Icons for Progressive Provenance Disclosure}

Our corpus identifies a user-grounded design vocabulary and the semantic liabilities attached to that vocabulary. \revise{We also provide design recommendations for how provenance topography can be integrated with existing systems, summarized in Table \ref{tab:design-recommendations}.  }

\subsubsection{\revise{Applications for C2PA}}
This need is particularly important as C2PA increasingly provides the provenance infrastructure underlying AI-content disclosures across major platforms, including Meta platforms (Facebook, Instagram, and Threads) and YouTube, where textual labels and associated icons often serve as users' first point of contact with provenance information~\cite{teamImprovingAILabels, C2PAUserExperience}. With a lack of entry point consistency, there is a risk of confusion for users interacting with the tool, lessening its ability to effectively communicate provenance information. 
For instance, C2PA's goal is to communicate the history of changes to the content, to verify content authenticity, as opposed to delineating the nuances of the categorization of human versus non-human contribution \cite{C2PAUserExperience}. The distinctions between Human-generated, Human-AI-generated, and AI-generated can shape users interpretations in the moment and in context, if they are also represented in the icon \cite{burrus2024unmasking, wittenberg2025labeling, gamage2025labeling}. 
\subsubsection{\revise{Applications for Social Media}}
Understanding user perceptions of categories and visual associations allows for designing for icons that are both recognizable and interpretable \cite{habib2021toggles}. Once these visual associations 
and meanings are understood, empirical work can ground and standardize disclosure icons across platforms, so that they can enter the collective visual consciousness of the online social environment. \revise{ One of the concerns of content origin icon labeling is that social media users may reject content once it shown to be labeled as AI-generated, as it is seen as fake or a 'waste of time' \cite{sewUserWillingnessEngage2025}. This is legitimate as there was a portion of the discussion dedicated to fears surrounding AI occurring 10 times
. However, there is also users that enjoy AI generated content if positive, with discussions outside of those 10 instances being neutral-positive, focusing on capturing proportional contribution or alerting, as opposed to AI-negativity leading to widespread attempts to capture intent (5 instances) \cite{sewUserWillingnessEngage2025}. Implementation on social media platform needs to balance these risks and benefits of disclosure, as mental models of the technology will evolve with the technology itself. }

\begin{table*}[ht]
\centering
\caption{\revise{Mapping design recommendations for provenance
iconography to their implications for C2PA and social
media platforms.}}
\label{tab:design-recommendations}
\footnotesize
\setlength{\tabcolsep}{2.5pt}
\renewcommand{\arraystretch}{0.95}
\setlength{\abovecaptionskip}{3pt}
\setlength{\belowcaptionskip}{0pt}
\begin{tabular}{@{}L{0.30\linewidth}L{0.32\linewidth}L{0.32\linewidth}@{}}
\toprule
\textbf{\revise{Design recommendations}} &
\textbf{\revise{Applications for C2PA}} &
\textbf{\revise{Applications for Social Media}} \\
\midrule

\multicolumn{3}{@{}l}{\textbf{\revise{1. Visual Convergence and Semantic Contestation}}} \\
\addlinespace[2pt]

\revise{1.1. Prioritize high visual convergence and low semantic contestation.} &
\revise{Inform the selection of standardized visual entry points to provenance information.} &
\revise{Reduce ambiguity and misinterpretation when users encounter provenance icons.} \\
\addlinespace

\revise{1.2. Minimize dependence on culturally and linguistically specific knowledge.} &
\revise{Support visual conventions that can be adopted internationally.} &
\revise{Accommodate diverse cultural, linguistic, generational, and technological backgrounds.} \\

\midrule
\multicolumn{3}{@{}l}{\textbf{\revise{2. Visual Composition and Communication of Contribution}}} \\
\addlinespace[2pt]

\revise{2.1. Combine visual elements to communicate contributions rather than actors alone.} &
\revise{Visually represent different forms of human and AI contribution supported by provenance records.} &
\revise{Help users distinguish human creation, human--AI collaboration, and AI generation at a glance.} \\
\addlinespace

\revise{2.2. Balance visual simplicity with semantic specificity.} &
\revise{Develop meaningful visual entry points without attempting to encode the entire content history.} &
\revise{Communicate meaningful distinctions while minimizing cognitive load and interface clutter.} \\

\midrule
\multicolumn{3}{@{}l}{\textbf{\revise{3. Scope of Provenance Disclosure}}} \\
\addlinespace[2pt]

\revise{3.1. Establish the scope of at-a-glance provenance communication.} &
\revise{Determine which provenance information should be surfaced through icons and which should remain in detailed records.} &
\revise{Prioritize information relevant to users’ immediate interpretation of content.} \\
\addlinespace

\revise{3.2. Position icons as entry points to layered provenance disclosure.} &
\revise{Connect first-layer visual indicators to detailed provenance information and creation history.} &
\revise{Enable access to additional information without interrupting everyday content consumption.} \\

\midrule
\multicolumn{3}{@{}l}{\textbf{\revise{4. Implementation and Standardization}}} \\
\addlinespace[2pt]

\revise{4.1. Promote cross-platform visual consistency.} &
\revise{Establish shared visual conventions across implementations of provenance infrastructure.} &
\revise{Reduce the need for users to relearn provenance indicators across platforms.} \\
\addlinespace

\revise{4.2. Evaluate candidate icons in context before standardization.} &
\revise{Establish empirical evidence for candidate symbols before recommending broader adoption.} &
\revise{Evaluate how icon interpretation interacts with content type, interface placement, accessibility, user perceptions, and engagement.} \\

\bottomrule
\end{tabular}
\end{table*}

\subsection{\revise{Recommendations for the design of future visual symbols and iconography}}
\subsubsection{\revise{Icon Design Elements To Avoid}}
\revise{The icons and icon elements that are to be avoided fall into the 'fragmented vocabulary' category (Figure \ref{fig:visual codes}), with both high semantic contestation and low visual convergence. Often those icons with high semantic have too much visual complexity, while low visual convergence has a high barrier of contextual entry to understand the link between the image and information attempting to be conveyed \cite{sun2026iconix}. 
While the sparkle is more recognizably tied to AI, the more tangible but further metaphorical magic item icons still have low visual convergence. Those icons in the orange or blue portion of Figure \ref{fig:visual codes} have either high recogniziability or a clear meaning, but not both together. Not all of these need to be discarded entirely, however, they are not strong candidates for standardization and may need to paired together to strengthen each other. Other elements with a high barrier of contextual entry are those that rely on specific cultural or linguistic knowledge. Text in isolation, meaning stand alone letters or centering text within the icon, also has a similar problem due to the specific linguistic knowledge it requires. Additionally, within our data no icon that relied on color meaning or a contrast of color had both high semantic contestation and low visual convergence. }

\subsubsection{\revise{Emerging Icon Design Candidates}}
\revise{To understand which icons and icon elements have the highest likelihood of successful adoption, we can look at those that have a combination of low semantic contestation and visual convergence (Table~\ref{tab:symbol-families}).
Certain straight forward links were validated, such as a link between the body as a primary marker for human influence, created, authorship.
With the intangibility of generative AI technologies, there was a grasp at universality that mostly relied on pre-existing associated symbols. Robot, machine and data forms are the most common and enduring association of AI while sparkle was a candidate not to be used standalone, but in combination with other tools symbol can be association with enhancement through its' metaphorical association of magic. Furthermore, other elements including, pencil, hammer which has visual convergence can work with the sparkle to get at the clarity of the artifact details being described, such as the human body, mechanical gear/tool, writing symbols.
Leaning on these shorthands can be a tangible metaphor for AI, with future evaluation into it's recognizably at scale, however, the symbols if in isolation in an icon can be insufficient at community the degree of human or AI involvement. 
}

\revise{Beyond the sparkle, other candidates include some Transhumanist imagery, which show the merging of AI and human contribution through combining the high visual convergence symbols of the two categories, the human body and robot images. 
This can be through the human body and robot handshaking, merging, or being shown in proportion next to each other. 
Additionally, the textual label of the letters 'AI' next to the human body symbol as a portion of contribution, is also a stronger candidate then either of those symbols alone. Within the discussion, meta-commentary on sketching decisions simplicity as a communication choice and universality as a goal back this up this as well \cite{collaud2022design, sun2026iconix}.
}

\subsection{Limitations \& Future Work}
While our four workshop sessions have provided valuable insights, 
there are some limitations of the work. 
Due to recruiting out of an American University, the pool of participants skewed \revise{towards adults and young adults that are} university-educated with the majority having studied the sciences, if not a technology field, increasing their familiarity with AI tools compared to the general population. 

Decontextualized elicitation allowed us to surface participants’ underlying mental models and visual associations without constraining them to a particular interface or content type, while contextualized activities could have enabled us to examine how those associations translated to the settings in which provenance indicators would ultimately appear. However, representations generated in the abstract may not fully reflect how participants interpret provenance when encountering an indicator alongside actual content. For example, a provenance icon displayed on an AI-generated image may be interpreted differently from the same icon presented in isolation, as characteristics of the image itself may shape expectations about its origin and, in turn, influence how the icon is understood. In future work, these findings should therefore be triangulated through studies that systematically vary the surrounding content and interface context, examining whether the meanings participants associate with provenance icons in isolation persist, shift, or interact with cues from the content on which they appear.

A 
future work \revise{that this study can support to} 
examine the \revise{ representative icons in the larger context of where they would appear within the UI, timing presentation, and if that differs based on medium of content. Also, how the icon would work as a first layer entry into provenance metadata.
This study, instead provide end user informed materials to design factorial vignette survey.} 

\bibliographystyle{ACM-Reference-Format}
\bibliography{sample-base.bib}

\appendix

\end{document}